%% file: neurips_2026.tex
\documentclass{article}

 \usepackage[main, final]{neurips_2026}

\usepackage[utf8]{inputenc} 
\usepackage[T1]{fontenc}    
\usepackage{hyperref}       
\usepackage{url}            
\usepackage{booktabs}       
\usepackage{amsfonts}       
\usepackage{nicefrac}       
\usepackage{microtype}      
\usepackage{xcolor}         
\usepackage{enumitem}

\usepackage{amsmath}
\usepackage{multirow}
\usepackage{makecell}
\usepackage{adjustbox}
\usepackage{graphicx}
\usepackage{subfigure}
\usepackage{colortbl}
\usepackage{comment} 
\usepackage{pifont}
\usepackage{wrapfig}
\usepackage{fontawesome5}

\definecolor{deepgreen}{RGB}{5,120,50}

\title{From Squeezing to Grounding: Visual Guided DPO for Multimodal Hallucination Mitigation}

\author{%
\textbf{Wenqi Liu}$^1$\footnotemark[1] \quad
\textbf{Hongxin He}$^1$\footnotemark[1] \quad
\textbf{Yunxiao Wang}$^1$\quad \\
\textbf{Xuemeng Song}$^2$\footnotemark[2] \quad
\textbf{Yupeng Hu}$^1$ \quad
\textbf{Yinwei Wei}$^1$\footnotemark[2] \\
$^1$Shandong University \
$^2$Southern University of Science and Technology \\ 
\texttt{liuwq\_bit@outlook.com, sxmustc@gmail.com, weiyinwei@hotmail.com} \\
}

\begin{document}
\renewcommand{\thefootnote}{\fnsymbol{footnote}}
\footnotetext[1]{Equal Contribution.}
\footnotetext[2]{Corresponding author.}

\maketitle

\input{sec/0_abstract}
\input{sec/1_intro}
\input{sec/2_preliminaries}
\input{sec/3_method}
\input{sec/4_experiments}
\input{sec/5_conclusion}

\begin{ack}
This work was supported by the Key R\&D Program of Shandong Province, China (Grant No.~2025CXGC020101) and the National Natural Science Foundation of China (Grant Nos.~62572282, 62376137, 62576195 and 62276155), and the Guangdong Province ZJRC Program (No.~ZJQNRC20250929103750012).
Beyond the funding disclosed above, the authors declare no competing financial or non-financial interests that could be perceived as influencing this work.
\end{ack}



\bibliographystyle{unsrt}
\bibliography{neurips_2026}


\newpage
\appendix
\input{sec/X_suppl}



\end{document}

%% file: sec/0_abstract.tex
\begin{abstract}
  Direct Preference Optimization (DPO) is widely used to reduce hallucination in Multimodal Large Language Models (MLLMs). Prior studies and our observations show that during DPO training, the log probabilities of chosen and rejected responses can decrease simultaneously, revealing the \emph{squeezing effect}. For MLLMs, the redistributed probability mass may move toward responses driven by language priors rather than visual evidence, weakening the role of the image and amplifying hallucination. Existing squeezing-aware methods constrain rejected updates with $\mathcal{V}$-usable information or generation confidence, while methods with anchor terms regularize the DPO implicit reward of chosen responses. Neither explicitly grounds the control signal in visual evidence. We propose Visual Guided Direct Preference Optimization (VGDPO), which relaxes negative updates on rejected responses according to multimodal squeezing risk. VGDPO estimates this risk by combining token-level visual dependency with phrase-level hallucination localization, defining a hallucination ratio for each rejected response. We further apply a related reweighting principle to a visual contrastive objective, providing additional supervision for chosen responses under the original image. Experiments on four hallucination benchmarks and five MLLM backbones show that VGDPO improves DPO log probability dynamics and reduces multimodal hallucination while maintaining informative responses. Code is available at \href{https://github.com/Liuwq-bit/VGDPO}{\faGithub\ \textcolor{blue}{Link}}.
\end{abstract}

%% file: sec/1_intro.tex
\section{Introduction}
\label{sec:intro}

Direct Preference Optimization (DPO)~\cite{rafailov2023direct} has become a standard preference optimization method for aligning large language models without training an explicit reward model. By increasing the implicit reward gap between chosen and rejected responses, DPO provides a simple way to learn from preference pairs. It has also been widely adopted for Multimodal Large Language Models (MLLMs), where faithful responses are treated as chosen responses and hallucinated or weakly grounded responses are treated as rejected responses~\cite{zhao2023beyond, xiao2025detecting, yang2025mitigating, liu2026videotempo, liu2026thinking}. These multimodal DPO methods reduce content unsupported by the image and preserve accurate responses that follow instructions.

\begin{figure}
    \centering
    \subfigure[Probability redistribution]{
        \label{fig:motivation_distribution}
        \includegraphics[width=0.33\linewidth]{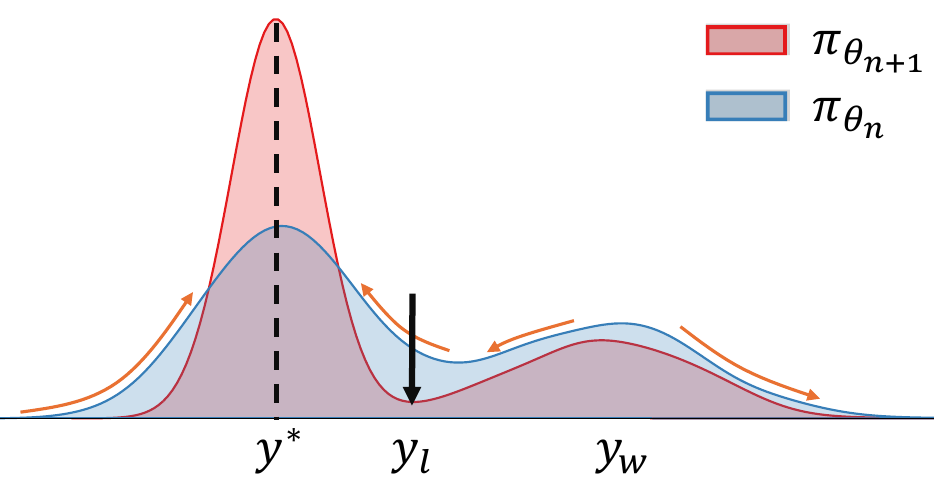}
    }%
    \subfigure[DPO dynamics]{
        \label{fig:motivation_dpo}
        \includegraphics[width=0.28\linewidth]{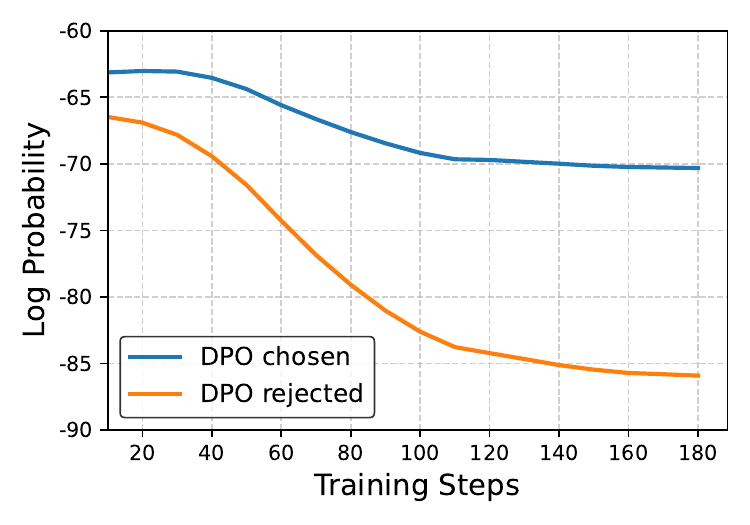}
        
    }%
    \subfigure[VGDPO dynamics]{
        \label{fig:motivation_vgdpo}
        \includegraphics[width=0.28\linewidth]{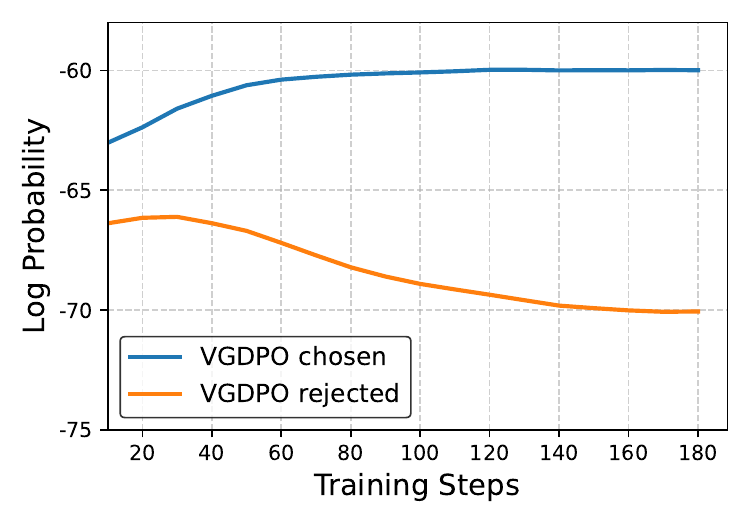}
    }
    \vspace{-10pt}
    \caption{Illustration of the \emph{squeezing effect} and the motivation of VGDPO. (a) The \emph{squeezing effect} redistributes probability mass away from both chosen ($y_w$) and rejected ($y_l$) responses toward high-confidence regions ($y^*$). (b) During DPO training, both log probabilities can decrease. (c) VGDPO increases the chosen log probability and decreases the rejected one.}
    \label{fig:motivation_example}
    \vspace{-20pt}
\end{figure}

However, DPO suffers from preference likelihood decay due to an undesirable training dynamic known as the \emph{squeezing effect}~\cite{ren2025learning}. As illustrated in Figure~\ref{fig:motivation_distribution}, when a large negative gradient is applied to a low confidence rejected response, a softmax model can suppress a broad output region and move probability mass toward existing high confidence regions, which can also reduce the likelihood of the chosen response. This risk is amplified by off-policy preference data~\cite{xiong2023iterative, guo2024direct, yang2025mitigating}. In DPO, fixed preference pairs are usually generated beforehand by another policy or an earlier checkpoint, while the model being optimized is the current policy. As their mismatch grows during training, both chosen and rejected responses can become relatively low-confidence under the current policy. Applying negative gradients to the rejected side in this case is more likely to trigger squeezing, redirecting probability mass toward high-confidence outputs already favored by the current policy~\cite{ren2025learning, wang2025vpo, zhang2025learning}.

In multimodal DPO, we observe the same phenomenon: the log probabilities of both chosen and rejected responses decrease simultaneously, as shown in Figure~\ref{fig:motivation_dpo}. The problem is more complex for MLLMs. On top of off-policy mismatch, they are influenced by both visual evidence and language priors~\cite{leng2024mitigating, wang2024mitigating, guan2024hallusionbench, ma2025genhancer}. Since most MLLMs are built from a pretrained language model and then aligned with visual inputs~\cite{wang2026time}, high-confidence outputs can be shaped by the language backbone. The suppressed probability mass may therefore move not to visually grounded outputs, but to responses favored by language priors. For example, given an image containing a red banana, an MLLM may still describe it as yellow or green because these colors are more associated with bananas in text. In this case, aggressively suppressing a rejected response can push the model away from low-confidence visual evidence and toward high-confidence language priors. As a result, DPO may reduce the absolute likelihood of visually grounded chosen responses while amplifying hallucinations caused by mismatches between generated content and image evidence.

Several recent studies alleviate the \emph{squeezing effect} from a general preference optimization perspective. For example, VPO~\cite{wang2025vpo} constrains the rejected branch according to $\mathcal{V}$-usable information~\cite{ethayarajh2022understanding, Xu2020A}, while CW-DPO~\cite{zhang2025learning} cools rejected responses using their average token log-probabilities. These methods reduce harmful updates on low-confidence rejected responses, but their reweighting criteria are not explicitly grounded in visual evidence. This is insufficient for MLLMs, where squeezing risk also depends on how much visually dependent hallucination-related content appears in the rejected response. Such content is repeatedly suppressed during DPO training, making the rejected response more likely to enter low-confidence regions that trigger squeezing.
Other multimodal DPO variants notice abnormal dynamics, but they address them from a different angle. Methods with anchor terms~\cite{wang2024mdpo, yang2025mitigating, liu2025mitigating, li2026iris} observe that the chosen implicit reward can decrease together with the rejected implicit reward, and therefore add an anchor term to stabilize the chosen side. Although this encourages a higher implicit reward for chosen responses, it cannot guarantee that they receive higher policy probabilities. More importantly, it does not directly control the excessive negative update of the rejected branch, which is the source of the \emph{squeezing effect} considered here.

These observations suggest that rejected responses should not be suppressed uniformly in multimodal DPO. As DPO training suppresses hallucination-related content, rejected responses with more visually dependent hallucination-related content are more likely to enter low-confidence regions and trigger squeezing, so they should receive weaker negative updates. Less risky rejected responses should stay close to standard DPO for preference discrimination. Based on this intuition, we propose \textbf{V}isual \textbf{G}uided \textbf{D}irect \textbf{P}reference \textbf{O}ptimization (VGDPO). To estimate the squeezing risk of each rejected response, VGDPO measures token-level visual dependency by comparing reference model likelihoods under the original image and a mosaic-corrupted image, and locates potentially hallucination-related phrases in rejected responses through semantic matching with chosen responses. These two signals define a hallucination ratio, used to relax the rejected branch according to multimodal squeezing risk. To further support the chosen response, VGDPO applies a similar reweighting principle to an auxiliary visual contrastive objective, which encourages higher likelihood under the original image than under the corrupted image. As shown in Figure~\ref{fig:motivation_vgdpo}, VGDPO improves the log probability dynamics by increasing the log probability of chosen responses while decreasing that of rejected~responses.

Our contributions are as follows.
\begin{itemize}[leftmargin=2em]
    \vspace{-5pt}
    \item We analyze the \emph{squeezing effect} in multimodal DPO and show that it can reduce the absolute likelihood of visually grounded responses, especially when negative updates act on rejected responses with visually dependent hallucinations.
    \item We propose VGDPO, which estimates the squeezing risk of rejected responses using token-level visual dependency and phrase-level hallucination localization, and relaxes the negative update on high-risk rejected responses. We further introduce a reweighted visual contrastive objective that provides supervision for chosen responses under original visual evidence.
    \item We evaluate VGDPO on four hallucination benchmarks and five MLLM backbones spanning the LLaVA, Muffin, and Qwen families. The results show improved log probability dynamics, stronger gains under larger policy mismatch, and a better balance between hallucination reduction and response informativeness.
\end{itemize}

%% file: sec/2_preliminaries.tex
\section{Preliminaries}

We first review multimodal DPO and introduce the notation used by VGDPO. Given a multimodal preference sample $(m,x,y_w,y_l)$, let $m$ denote the image, $x$ denote the textual query, and $y_w$ and $y_l$ denote the chosen and rejected responses. DPO~\cite{rafailov2023direct} optimizes a policy from preference pairs without training an explicit reward model. It rewrites the reward of a response $y$ to a prompt $x$ as
\begin{equation}
r(x,y)
=
\beta \log \frac{\pi_\theta(y\mid x)}{\pi_{\mathrm{ref}}(y\mid x)}
+
\beta \log Z(x),
\end{equation}
where $\pi_\theta$ is the policy model, $\pi_{\mathrm{ref}}$ is the reference model, $Z(x)$ is the partition function, and $\beta$ controls the deviation from the reference policy. Combined with the Bradley-Terry model~\cite{bradley1952rank},
\begin{equation}
p(y_w \succ y_l \mid x)
=
\sigma\big(r(x,y_w)-r(x,y_l)\big),
\end{equation}
DPO maximizes the likelihood of the observed preference pairs.

In the multimodal setting, the prompt is augmented with the image $m$. Therefore, for a chosen response $y_w$ and a rejected response $y_l$, the standard multimodal DPO objective is
\begin{equation}
\mathcal{L}_{\mathrm{DPO}}
=
-\mathbb{E}_{(m,x,y_w,y_l)\sim\mathcal{D}}
\left[
\log \sigma
\left(
\beta \log \frac{\pi_\theta(y_w\mid m,x)}{\pi_{\mathrm{ref}}(y_w\mid m,x)}
-
\beta \log \frac{\pi_\theta(y_l\mid m,x)}{\pi_{\mathrm{ref}}(y_l\mid m,x)}
\right)
\right].
\end{equation}
This objective increases the implicit reward gap between $y_w$ and $y_l$, but it does not necessarily increase the absolute log probability of $y_w$. Existing methods with anchor terms~\cite{wang2024mdpo, yang2025mitigating, liu2025mitigating, li2026iris} further observe that the chosen implicit reward can decrease together with the rejected implicit reward during training, and therefore add a regularization term on the chosen implicit reward:
\begin{equation}
\mathcal{L}_{\mathrm{anchor}}
=
-\mathbb{E}_{(m,x,y_w)\sim\mathcal{D}}
\left[
\log\sigma
\left(
\beta\log\frac{\pi_\theta(y_w\mid m,x)}{\pi_{\mathrm{ref}}(y_w\mid m,x)}
\right)
\right].
\end{equation}
This term helps stabilize the chosen response relative to the reference model. However, improving this relative reward does not directly control the absolute log probability of $y_w$, nor does it control the rejected branch that introduces strong negative updates. As discussed in Section~\ref{sec:intro}, when preference-pair responses become relatively low-confidence under the current policy, negative updates on the rejected side may reduce the log probabilities of both $y_w$ and $y_l$ and move probability mass toward high-confidence outputs shaped by language priors. VGDPO therefore keeps the pairwise preference structure of DPO, but relaxes the negative update on the rejected branch according to visual dependency and hallucination localization.

%% file: sec/3_method.tex
\section{Method}

\begin{figure}
    \centering
    \includegraphics[width=\linewidth]{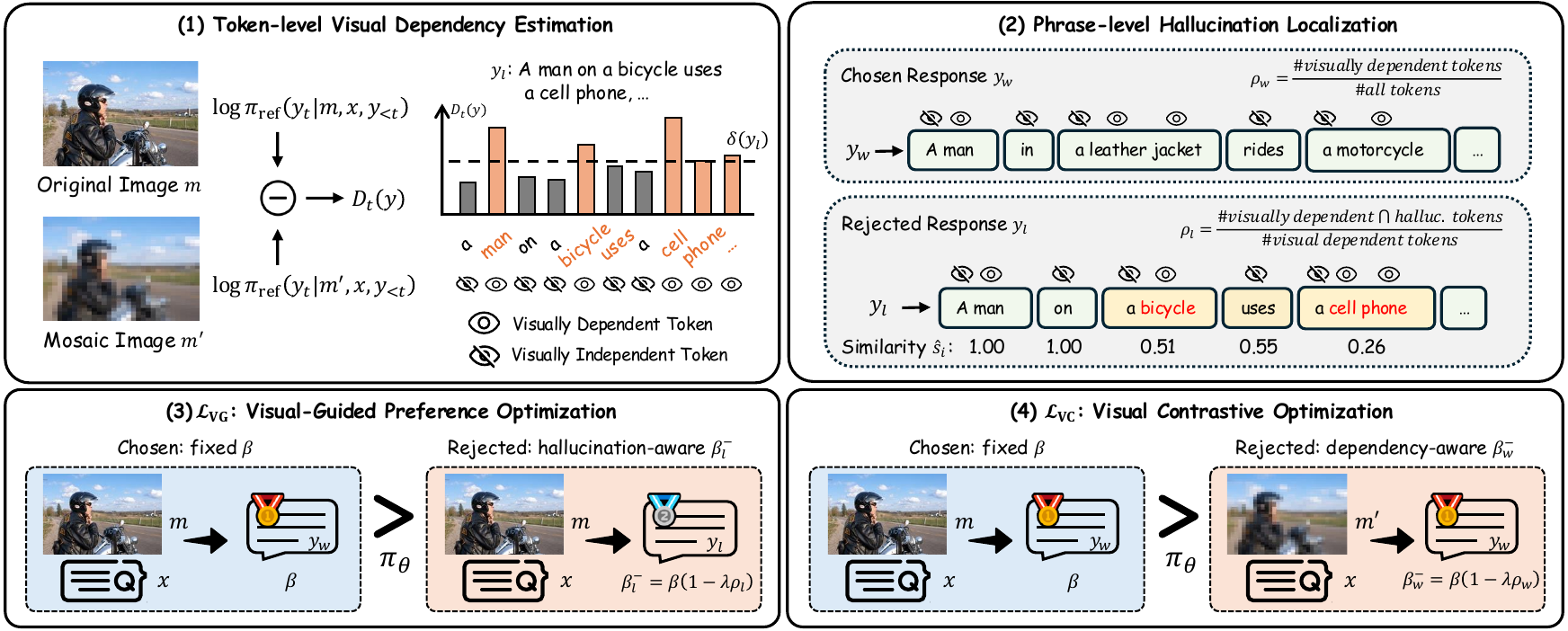}
    \caption{Overview of VGDPO. VGDPO estimates token-level visual dependency and phrase-level hallucination localization to relax high-risk rejected updates, and uses a related visual contrastive objective to supervise chosen responses.}
    \label{fig:method_main}
    \vspace{-1em}
\end{figure}

In this section, we introduce VGDPO, which relaxes negative updates on the rejected branch according to multimodal squeezing risk. VGDPO first combines token-level visual dependency with phrase-level hallucination localization to define a hallucination ratio for each rejected response. Visual dependency identifies tokens whose likelihood relies on image evidence, while hallucination localization identifies phrases that may conflict with the chosen response. Their combination focuses the risk estimate on content that is both visually dependent and potentially erroneous. A higher ratio leads to stronger relaxation of the rejected update, while a lower ratio keeps the objective closer to standard DPO for preference discrimination. VGDPO further applies a similar reweighting principle to a visual contrastive objective, providing supervision for chosen responses under the original image. Figure~\ref{fig:method_main} gives an overview of the method.

\subsection{Multimodal Squeezing Risk Estimation}

\paragraph{Token-level Visual Dependency Estimation}

We estimate whether a token relies on visual evidence by comparing its likelihood under the original image and a corrupted image. We obtain the corrupted image $m'$ by applying $32\times32$ mosaic corruption to $m$. This operation keeps the coarse spatial layout while removing fine-grained details such as object attributes and textures, which are often involved in visual hallucinations.

For a response sequence $y=(y_1,\ldots,y_L)$, we define the visual dependency score of token $y_t$ as
\begin{equation}
D_t(y) = \log \pi_{\mathrm{ref}}(y_t \mid m, x, y_{<t}) - \log \pi_{\mathrm{ref}}(y_t \mid m', x, y_{<t}).
\end{equation}
A larger $D_t(y)$ means that the token becomes much less likely after visual details are removed, indicating stronger dependence on the image. A smaller score means that the token is less affected by visual corruption and is more likely supported by language priors.

We use a response-specific threshold $\delta(y)=\frac{1}{L}\sum_{t=1}^{L}D_t(y)$ to identify visually dependent tokens. Tokens with $D_t(y)>\delta(y)$ are treated as visually dependent. This adaptive threshold avoids using a fixed global cutoff for responses with different lengths and visual contents.

\paragraph{Phrase-level Hallucination Localization}

We locate potentially hallucination-related content in the rejected response by using the chosen response as a semantic reference. Since the chosen response is expected to be better grounded in the image, rejected phrases that deviate from it are more likely to contain erroneous visual content. We segment both responses into phrase sets $P(y)=\{p_1,p_2,\dots,p_n\}$ with spaCy\footnote{https://spacy.io/}, and encode each phrase as $e_i=F_{\mathrm{MiniLM}}(p_i)$ using \texttt{all-MiniLM-L6-v2}~\cite{wang2020minilm}.

Let $P^+ = \{p_1^+, \ldots, p_{n_w}^+\}$ and $P^- = \{p_1^-, \ldots, p_{n_l}^-\}$ be the phrase sets of $y_w$ and $y_l$. For each rejected phrase $p_i^-$, we compute its maximum semantic similarity to the chosen phrases:
\begin{equation}
\hat{s}_i = \max_{1\leq j \leq n_w} \frac{(e_i^-)^\top e_j^+}{\|e_i^-\|\,\|e_j^+\|}, \quad i \in \{1, \ldots, n_l\}.
\end{equation}
If $\hat{s}_i$ is larger than the similarity threshold $\eta$, the rejected phrase is considered semantically consistent with the chosen response. Otherwise, it is marked as potentially erroneous. We collect all tokens belonging to these potentially erroneous rejected phrases as $E_l = \{y_{l,t} \mid y_{l,t} \in p_i^-,\ \hat{s}_i \leq \eta\}$.

\subsection{Visual Guided Reweighting for Rejected Responses}

The squeezing effect is mainly caused by the negative branch of DPO. As discussed in Appendix~\ref{appendix:gradient}, reducing the coefficient of this branch weakens excessive negative updates on rejected responses and can also strengthen the optimization signal on chosen responses. In MLLMs, this reduction should depend on the content of the rejected response. We use the proportion of visually dependent hallucination-related tokens as a proxy for squeezing risk. Rejected responses with a high proportion receive stronger relaxation of the negative update, while responses with a low proportion stay closer to standard DPO to preserve the model's ability to distinguish them from chosen responses.

We then measure the proportion of visually dependent rejected tokens that are also potentially erroneous:
\begin{equation}
\label{eq:rho_l}
\rho_l =
\frac{
\sum_{t=1}^{L_l}
\mathbb{I}
\big(
 y_{l,t}\in E_l \;\wedge\; D_t(y_l)>\delta(y_l)
\big)
}{
\sum_{t=1}^{L_l}\mathbb{I}\big(D_t(y_l)>\delta(y_l)\big)
},
\end{equation}
where $L_l$ is the length of $y_l$, $\mathbb{I}(\cdot)$ is the indicator function. The value $\rho_l$ measures how much of the visually dependent part of the rejected response is potentially hallucination related. A larger $\rho_l$ indicates higher squeezing risk, while a smaller $\rho_l$ indicates that the response should remain closer to standard preference learning.

The hallucination-aware negative coefficient is defined as
\begin{equation}
\label{eq:beta1}
\beta_l^- = \beta(1-\lambda\rho_l),
\end{equation}
where $\lambda$ controls the reweighting strength. The resulting visual guided preference objective is
\begin{equation}
\mathcal{L}_{\mathrm{VG}}
=
-\mathbb{E}_{(m,x,y_w,y_l)\sim\mathcal{D}}
\left[
\log \sigma\left(
\beta \log\frac{\pi_\theta(y_w\mid m,x)}{\pi_{\mathrm{ref}}(y_w\mid m,x)}
-
\beta_l^- \log\frac{\pi_\theta(y_l\mid m,x)}{\pi_{\mathrm{ref}}(y_l\mid m,x)}
\right)
\right].
\end{equation}
When $\rho_l$ is large, VGDPO reduces $\beta_l^-$ and weakens the negative update on the rejected branch. This avoids over suppressing rejected responses with higher squeezing risk. When $\rho_l$ is small, $\beta_l^-$ remains close to $\beta$, so the objective stays close to standard DPO. This keeps enough rejection pressure for samples with lower squeezing risk and preserves preference discrimination.

\subsection{Visual Contrastive Objective with Reweighted Negative Branch}
\label{sec:visual_contrastive_loss}

The visual guided preference objective alleviates squeezing by relaxing negative updates on high-risk rejected responses. However, we empirically observe that reweighting the rejected branch alone may not provide enough supervision for the chosen branch. The log probability of the chosen response can increase early in training and decrease again later. To supplement the positive branch gradient, we adopt the visual contrastive objective used in existing studies~\cite{wang2024mdpo, xie2024v, jiang2025modality, yang2025mitigating}, which compares the chosen response under the original image $m$ and the corrupted image $m'$. On top of this objective, we introduce reweighted negative-gradient control on the corrupted-image branch. This objective encourages the policy to assign higher likelihood to $y_w$ when the original visual evidence is available.

Following a related principle, we reweight the corrupted image branch according to the visual dependency of the chosen response. Unlike the standard preference objective, the negative branch here is also $y_w$, but conditioned on the corrupted image. Therefore, its coefficient should depend on how much the chosen response relies on visual evidence. Let $\rho_w = \frac{1}{L_w}\sum_{t=1}^{L_w}\mathbb{I}\big(D_t(y_w)>\delta(y_w)\big)$, where $L_w$ is the length of $y_w$, and define $\beta_w^- = \beta(1-\lambda\rho_w)$. The visual contrastive objective is then
\begin{equation}
\mathcal{L}_{\mathrm{VC}}
=
-\mathbb{E}_{(m,m',x,y_w)\sim\mathcal{D}}
\left[
\log \sigma\left(
\beta\log\frac{\pi_\theta(y_w\mid m,x)}{\pi_{\mathrm{ref}}(y_w\mid m,x)}
-
\beta_w^- \log\frac{\pi_\theta(y_w\mid m',x)}{\pi_{\mathrm{ref}}(y_w\mid m',x)}
\right)
\right].
\end{equation}

The visual contrastive objective complements the visual guided preference objective. The preference objective relaxes high-risk rejected updates, while the contrastive objective supplies an additional gradient for the chosen response under the original image.

\subsection{Overall Objective}

The final training objective combines these two objectives.
\begin{equation}
\mathcal{L}_{\mathrm{VGDPO}}
=
\mathcal{L}_{\mathrm{VG}}
+
\gamma \mathcal{L}_{\mathrm{VC}},
\end{equation}
where $\gamma$ balances the two objectives. In this form, VGDPO keeps the pairwise preference learning of DPO, relaxes the negative update for rejected responses with high squeezing risk, and keeps low-risk rejected responses close to standard DPO. Both the visual dependency scores and the phrase-level semantic matching scores are computed during preprocessing, so its training cost is similar to methods that also introduce a visual contrastive objective.

%% file: sec/4_experiments.tex
\section{Experiments}

\begin{table}
  \caption{Main experimental results. The best and second-best results under the same setting are highlighted in boldface and underlined, respectively.}
  \label{table:main_results}
  \centering
  \begin{adjustbox}{width=0.95\textwidth}
      \begin{tabular}{lc|cccc|cc|ccc|cc}
        \toprule
        \multirow{2}{*}{Model} & \multirow{2}{*}{Data Size} & \multicolumn{4}{c|}{AMBER} & \multicolumn{2}{c|}{MMHal-Bench} & \multicolumn{3}{c|}{HallusionBench} & \multicolumn{2}{c}{POPE} \\ 
        \cmidrule(r){3-6} \cmidrule(r){7-8} \cmidrule(r){9-11} \cmidrule(r){12-13}
        & & CHAIR$\downarrow$ &Cover$\uparrow$ &Hal$\downarrow$ & Cog$\downarrow$ & Score$\uparrow$ & Hal$\downarrow$ & qAcc$\uparrow$ & fAcc$\uparrow$ & aAcc$\uparrow$ & Adv.$\uparrow$ & All$\uparrow$ \\
        \midrule
        \textbf{LLaVA-1.5-7B}~\cite{liu2023visual} & \ding{55} & 8.8 & 50.3 & 39.9 & 4.9 & 2.48 & 54.2 & 3.07 & 10.69 & 37.37 & 84.8 & 87.0 \\
        +LLaVA-RLHF~\cite{sun2024aligning} & 122k & 10.3 & 50.3 & 49.7 & 5.2 & 2.00 & 66.7 & 5.05 & 9.82 & 34.45 & 81.0 & 84.8 \\
        +POVID~\cite{zhou2024aligning} & 17k & 5.3 & 49.6 & 28.4 & 3.2 & 2.28 & 56.2 & 4.61 & 8.38 & 37.90 & 84.4 & 87.1 \\
        +HALVA~\cite{sarkar2025mitigating} & 21.5k & 8.9 & 51.1 & 39.4 & 4.5 & 2.14 & 60.4 & 4.83 & 10.69 & 39.94 & 84.1 & 85.5 \\
        +HA-DPO~\cite{zhao2023beyond} & 6k & 7.7 & 48.8 & 35.5 & 4.2 & 1.97 & 61.5 & 3.51 & 10.98 & 39.68 & 83.6 & 85.4 \\
        +RLAIF-V~\cite{yu2025rlaif} & 74.8k & 2.9 & 50.5 & 15.8 & 0.9 & 3.04 & 39.6 & 3.51 & 2.89 & 29.67 & 83.3 & 84.8 \\
        +TPR~\cite{he2025systematic} & 21.4k & 3.0 & 48.6 & 16.6 & 1.2 & 2.76 & 42.7 & 3.95 & 7.80 & 34.54 & 82.9 & 84.0 \\
        +OPA-DPO~\cite{yang2025mitigating} & 4.8k & 2.6 & 45.5 & 12.4 & 1.0 & 2.83 & 46.9 & 5.05 & 8.67 & 36.58 & 82.7 & 83.7 \\
        +SymMPO~\cite{liu2025mitigating} & 21.4k & 5.4 & 49.7 & 27.1 & 3.0 & 2.89 & 42.7 & 5.05 & 10.11 & 38.88 & 79.9 & 80.3 \\
        \rowcolor[HTML]{ECF4FF} 
        \textbf{+DPO}~\cite{rafailov2023direct} & 6k & \textbf{2.8} & 45.0 & \textbf{14.0} & \textbf{0.9} & \underline{2.71} & \underline{47.9} & 2.63 & 9.82 & 34.18 & \underline{84.5} & \textbf{86.2} \\
        \rowcolor[HTML]{ECF4FF} 
        \textbf{+Anchor}~\cite{wang2024mdpo, yang2025mitigating, liu2025mitigating, li2026iris} & 6k & 4.6 & \textbf{50.4} & 22.6 & 2.4 & 2.64 & 52.1 & \underline{3.07} & \underline{10.40} & \textbf{37.82} & \underline{84.5} & 86.0 \\
        \rowcolor[HTML]{ECF4FF} 
        \textbf{+CW-DPO}~\cite{zhang2025learning} & 6k & 4.8 & 48.0 & 22.2 & 2.0 & 2.66 & 51.0 & \textbf{3.51} & 9.82 & 35.69 & 84.2 & \underline{86.1} \\
        \rowcolor[HTML]{ECF4FF} 
        \textbf{+VGDPO (Ours)} & 6k & \underline{3.7} & \underline{49.3} & \underline{18.0} & \underline{1.8} & \textbf{2.89} & \textbf{45.8} & \textbf{3.51} & \textbf{11.27} & \underline{37.11} & \textbf{84.6} & \textbf{86.2} \\
        \midrule
        \textbf{LLaVA-1.5-13B}~\cite{liu2023visual} & \ding{55} & 8.7 & 50.5 & 38.1 & 4.0 & 2.32 & 59.4 & 4.17 & 7.22 & 38.52 & 85.4 & 88.5 \\
        +LLaVA-RLHF~\cite{sun2024aligning} & 122k & 9.0 & 50.3 & 42.8 & 4.8 & 2.15 & 66.7 & 6.37 & 9.24 & 37.02 & 81.7 & 83.7 \\
        +HALVA~\cite{sarkar2025mitigating} & 21.5k & 8.4 & 51.0 & 36.5 & 3.9 & 2.30 & 57.3 & 6.15 & 8.38 & 36.93 & 85.8 & 87.2 \\
        +HSA-DPO~\cite{xiao2025detecting} & 8k & 2.8 & 45.4 & 14.6 & 1.5 & 2.55 & 50.0 & 3.95 & 6.06 & 36.58 & 85.1 & 87.3 \\
        +OPA-DPO~\cite{yang2025mitigating} & 4.8k & 2.7 & 47.5 & 12.5 & 1.0 & 3.05 & 38.5 & 3.95 & 9.53 & 36.75 & 84.9 & 86.1 \\
        +SymMPO~\cite{liu2025mitigating} & 21.4k & 4.3 & 52.7 & 23.7 & 1.9 & 3.01 & 39.6 & 6.81 & 9.24 & 37.11 & 82.3 & 82.9 \\
        \rowcolor[HTML]{ECF4FF} 
        \textbf{+DPO}~\cite{rafailov2023direct} & 6k & \underline{3.4} & 45.2 & \textbf{14.8} & \textbf{1.0} & \underline{2.95} & \underline{44.8} & \underline{5.05} & \textbf{7.22} & 35.87 & 85.3 & 87.0 \\
        \rowcolor[HTML]{ECF4FF} 
        \textbf{+Anchor}~\cite{wang2024mdpo, yang2025mitigating, liu2025mitigating, li2026iris} & 6k & 3.9 & \textbf{50.0} & 19.1 & 1.6 & 2.86 & 46.9 & \underline{5.05} & \underline{6.64} & \underline{37.55} & \underline{85.5} & \underline{87.5} \\
        \rowcolor[HTML]{ECF4FF} 
        \textbf{+CW-DPO}~\cite{zhang2025learning} & 6k & 5.1 & \underline{48.6} & 24.4 & 1.9 & 2.86 & \underline{44.8} & 4.61 & 5.49 & 33.03 & 85.6 & \textbf{87.8} \\
        \rowcolor[HTML]{ECF4FF} 
        \textbf{+VGDPO (Ours)} & 6k & \textbf{3.1} & 48.2 & \underline{15.9} & \underline{1.2} & \textbf{3.01} & \textbf{42.7} & \textbf{5.49} & 6.06 & \textbf{38.88} & \textbf{85.7} & \textbf{87.8} \\
        \midrule
        \textbf{Muffin-13B}~\cite{yu2023reformulating} & \ding{55} & 13.5 & 52.8 & 57.4 & 6.7 & 2.60 & 67.7 & 3.29 & 8.09 & 34.98 & 78.7 & 80.7 \\
        +RLHF-V~\cite{yu2024rlhf} & 1.4k & 9.1 & 47.8 & 32.5 & 3.5 & 2.97 & 57.0 & 6.81 & 11.27 & 40.12 & 84.7 & 86.5 \\
        \rowcolor[HTML]{ECF4FF} 
        \textbf{+DPO}~\cite{rafailov2023direct} & 6k & 7.4 & \underline{50.5} & 31.4 & \underline{3.1} & \underline{2.94} & 58.0 & 5.05 & 8.09 & 35.25 & \underline{73.8} & 74.1 \\
        \rowcolor[HTML]{ECF4FF} 
        \textbf{+Anchor}~\cite{wang2024mdpo, yang2025mitigating, liu2025mitigating, li2026iris} & 6k & \underline{7.2} & \textbf{50.7} & \underline{31.2} & 3.3 & 2.86 & \underline{57.3} & \underline{5.93} & \underline{9.24} & \textbf{37.20} & 73.6 & \underline{74.2} \\
        \rowcolor[HTML]{ECF4FF} 
        \textbf{+CW-DPO}~\cite{zhang2025learning} & 6k & \underline{7.2} & 49.7 & 33.1 & 3.7 & 2.34 & 55.2 & 4.17 & 8.67 & 34.18 & 60.6 & 64.0 \\
        \rowcolor[HTML]{ECF4FF} 
        \textbf{+VGDPO (Ours)} & 6k & \textbf{6.9} & \underline{50.5} & \textbf{29.8} & \textbf{2.9} & \textbf{3.06} & \textbf{51.0} & \textbf{6.37} & \textbf{9.53} & \underline{36.93} & \textbf{74.0} & \textbf{74.7} \\
        \midrule
        \textbf{Qwen2.5-VL-3B}~\cite{bai2025qwen25vl} & \ding{55} & 8.1 & \textbf{69.5} & 51.9 & 5.6 & \underline{3.70} & 40.6 & 10.76 & 19.94 & 44.99 & 86.2 & 87.3 \\
        \rowcolor[HTML]{ECF4FF} 
        \textbf{+DPO}~\cite{rafailov2023direct} & 6k & 6.2 & \underline{66.3} & 43.9 & 4.2 & \textbf{3.89} & \textbf{34.4} & 11.86 & 20.80 & 43.57 & 86.2 & 87.1 \\
        \rowcolor[HTML]{ECF4FF} 
        \textbf{+Anchor}~\cite{wang2024mdpo, yang2025mitigating, liu2025mitigating, li2026iris} & 6k & \underline{4.3} & 56.6 & \underline{22.0} & \underline{1.7} & 3.40 & \underline{37.5} & 14.72 & \underline{23.12} & 48.62 & 86.3 & 87.5 \\
        \rowcolor[HTML]{ECF4FF} 
        \textbf{+CW-DPO}~\cite{zhang2025learning} & 6k & 5.1 & 50.2 & 24.6 & 2.4 & 2.98 & 47.9 & \underline{15.60} & 22.83 & \underline{48.98} & \underline{86.5} & \textbf{89.4} \\
        \rowcolor[HTML]{ECF4FF} 
        \textbf{+VGDPO (Ours)} & 6k & \textbf{4.0} & 50.7 & \textbf{19.5} & \textbf{1.6} & 3.46 & 40.6 & \textbf{16.26} & \textbf{23.41} & \textbf{49.15} & \textbf{86.7} & \underline{88.3} \\
        \midrule
        \textbf{Qwen3.5-2B}~\cite{bai2025qwen3} & \ding{55} & 9.3 & \textbf{76.6} & 69.3 & 4.7 & \underline{4.61} & 32.3 & 13.40 & 22.54 & 43.93 & \underline{87.8} & \textbf{89.5} \\
        \rowcolor[HTML]{ECF4FF} 
        \textbf{+DPO}~\cite{rafailov2023direct} & 6k & 6.2 & \underline{72.3} & 47.7 & 2.3 & \textbf{4.82} & \underline{24.0} & 15.38 & 22.83 & 45.26 & 87.2 & 88.4 \\
        \rowcolor[HTML]{ECF4FF} 
        \textbf{+Anchor}~\cite{wang2024mdpo, yang2025mitigating, liu2025mitigating, li2026iris} & 6k & \textbf{2.4} & 57.4 & 15.7 & \textbf{0.9} & 3.82 & 28.1 & 17.36 & \textbf{24.56} & 46.58 & \underline{87.8} & \textbf{89.5} \\
        \rowcolor[HTML]{ECF4FF} 
        \textbf{+CW-DPO}~\cite{zhang2025learning} & 6k & \underline{2.6} & 51.0 & \underline{13.6} & 1.3 & 3.71 & 27.1 & \underline{18.90} & \underline{23.12} & \underline{47.82} & 87.7 & \underline{89.2} \\
        \rowcolor[HTML]{ECF4FF} 
        \textbf{+VGDPO (Ours)} & 6k & \textbf{2.4} & 56.0 & \textbf{13.1} & \textbf{0.8} & 3.95 & \textbf{21.9} & \textbf{19.34} & \textbf{24.56} & \textbf{48.09} & \textbf{88.0} & \textbf{89.5} \\
        \bottomrule
      \end{tabular} \vspace{-1em}
  \end{adjustbox}\vspace{-1em}
\end{table}

\subsection{Experimental Setup}
\label{sec:experimental_setup}

\paragraph{Implementation Details} 
We evaluate VGDPO on five backbones: LLaVA-1.5-7B, LLaVA-1.5-13B~\cite{liu2023visual}, Muffin-13B~\cite{yu2023reformulating}, Qwen2.5-VL-3B~\cite{bai2025qwen25vl}, and Qwen3.5-2B~\cite{bai2025qwen3}, with details in Appendix~\ref{appendix:experimental_details}. We train all backbones on 6k instances sampled from the 21.4k TPR~\cite{he2025systematic} dataset. For controlled training across all five backbones, we use $\beta=0.1$, a learning rate of $1\times10^{-6}$, a batch size of 64, and 2 epochs on 8 NVIDIA RTX PRO 6000 GPUs. We tune VGDPO over $\eta \in \{0.6, 0.7, 0.8, 0.9\}$, $\lambda \in \{1.0, 0.8, 0.6, 0.4\}$, and $\gamma \in \{0.0, 0.2, 0.4, 0.6\}$.

\vspace{-5pt}
\paragraph{Evaluation Metrics}
We evaluate on four multimodal hallucination benchmarks covering generative and discriminative settings: AMBER~\cite{wang2023amber}, MMHal-Bench~\cite{sun2024aligning}, HallusionBench~\cite{guan2024hallusionbench}, and POPE~\cite{li2023evaluating}. Detailed benchmark descriptions and metrics are given in Appendix~\ref{appendix:experimental_details}.

\vspace{-5pt}
\paragraph{Baselines}
We compare with representative multimodal alignment methods that provide public checkpoints, including LLaVA-RLHF~\cite{sun2024aligning}, POVID~\cite{zhou2024aligning}, HALVA~\cite{sarkar2025mitigating}, HA-DPO~\cite{zhao2023beyond}, RLAIF-V~\cite{yu2025rlaif}, TPR~\cite{he2025systematic}, OPA-DPO~\cite{yang2025mitigating}, SymMPO~\cite{liu2025mitigating}, HSA-DPO~\cite{xiao2025detecting}, and RLHF-V~\cite{yu2024rlhf}. These checkpoints use different data and training recipes. For a controlled comparison, we also train vanilla DPO, a DPO variant with an anchor term, and CW-DPO on the same 6k data as VGDPO. Since the official CW-DPO code is not publicly available, we implement its two-stage training procedure following the paper, including smoothing SFT and confidence-weighted DPO.

\begin{figure}
    \centering
    \subfigure[LLaVA-1.5-7B]{
      \label{fig:probe_data_llava7b}
      \includegraphics[width=0.3\linewidth]{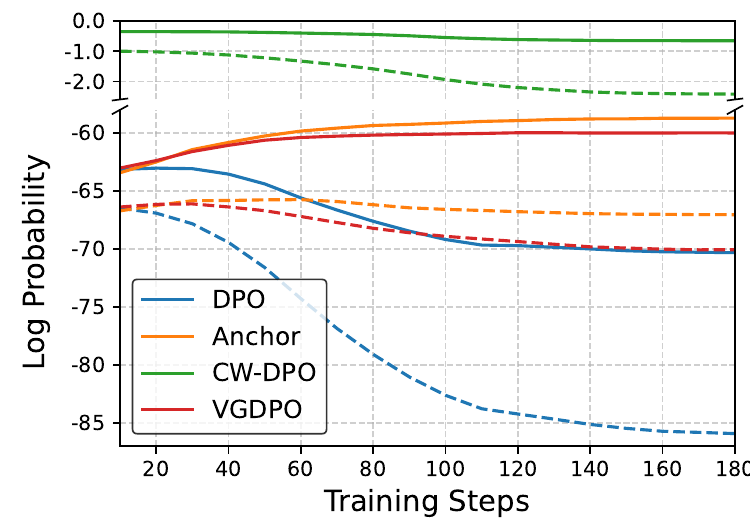}
    }%
    \subfigure[LLaVA-1.5-13B]{
      \label{fig:probe_data_llava13b}
      \includegraphics[width=0.3\linewidth]{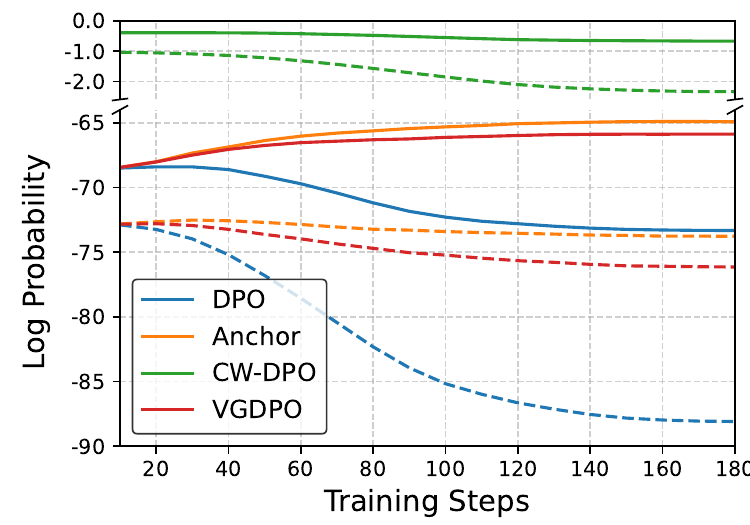}
    }%
    \subfigure[Muffin-13B]{
      \label{fig:probe_data_muffin}
      \includegraphics[width=0.3\linewidth]{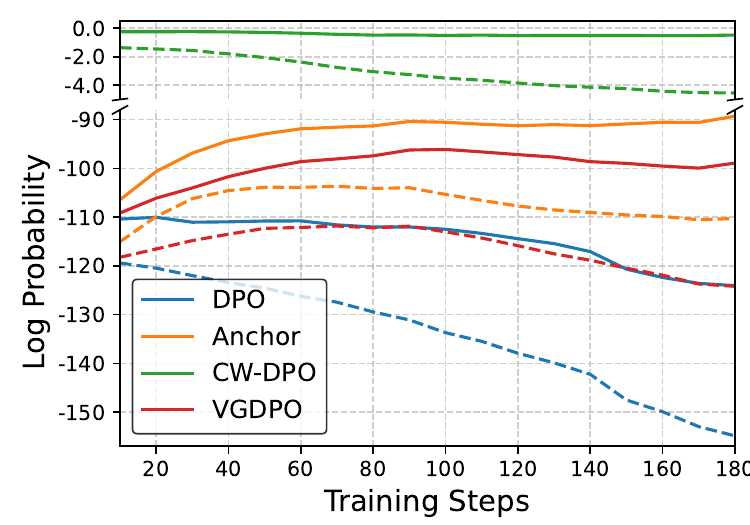}
    }
    \vspace{-8pt}
    \caption{Training dynamics on the probe set under DPO, Anchor, CW-DPO, and VGDPO across three backbones. Solid denotes chosen, dashed denotes rejected.}
    \label{fig:probe_data}
\end{figure}

\subsection{Main Results}

Table~\ref{table:main_results} reports the results across five backbones. Under the controlled 6k-data setting, VGDPO provides the most consistent balance between hallucination reduction and response informativeness. On LLaVA and Muffin, it generally achieves the best results on MMHal-Bench and HallusionBench with competitive AMBER coverage and POPE accuracy. Although DPO sometimes gives lower AMBER hallucination scores, its lower coverage suggests that this improvement partly comes from less informative responses. The two Qwen models initially produce verbose, high-coverage responses with more unsupported content, whereas the chosen responses in our 6k data are shorter and better grounded. VGDPO shifts them toward this preferred style, reducing AMBER hallucination while retaining more coverage than CW-DPO and achieving the best overall HallusionBench results with competitive POPE accuracy. The base models or DPO occasionally score higher on MMHal-Bench because its GPT-based evaluation also rewards informativeness and may favor longer responses. Since the preference data are constructed with LLaVA-1.5-7B, the lower response probabilities of the other backbones in Figure~\ref{fig:logprob} indicate stronger policy mismatch, under which VGDPO generally yields larger gains. These results support content-aware squeezing mitigation on recent MLLM architectures, although gains vary across benchmarks.

To study training dynamics, we sample 200 preference pairs from the training set as probe data and track the log probabilities of chosen and rejected responses during training. Figure~\ref{fig:probe_data} gives a closer look at the curves. With vanilla DPO, both chosen and rejected log probabilities decrease, matching the squeezing behavior discussed in Section~\ref{sec:intro}. Anchor mainly regularizes the chosen response's implicit reward. The chosen log probability increases, but the rejected response is not sufficiently suppressed, so the preference contrast remains weak. CW-DPO has higher log probabilities for both branches because smoothing SFT raises both chosen and rejected responses. However, its second-stage DPO does not clearly enlarge their margin, making it difficult for the model to distinguish chosen responses from rejected ones. This may explain its weaker benchmark trade-off. VGDPO shows a clearer preference learning pattern: the chosen log probability increases, while the rejected log probability decreases. This suggests that VGDPO alleviates squeezing while preserving discriminative pressure.

\subsection{Ablation Study}
\begin{figure}
    \vspace{-10pt}
    \centering
    \subfigure[Similarity threshold $\eta$]{
      \label{fig:ablation_eta}
      \includegraphics[width=0.3\linewidth]{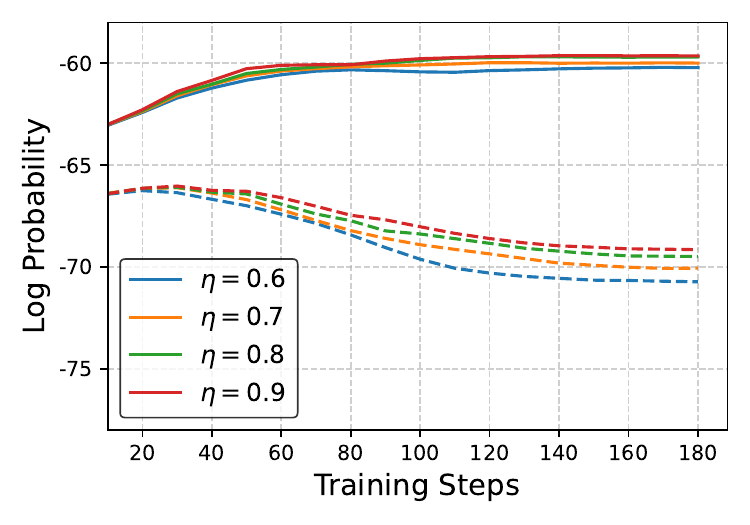}
    }%
    \subfigure[Reweighting strength $\lambda$]{
      \label{fig:ablation_lambda}
      \includegraphics[width=0.3\linewidth]{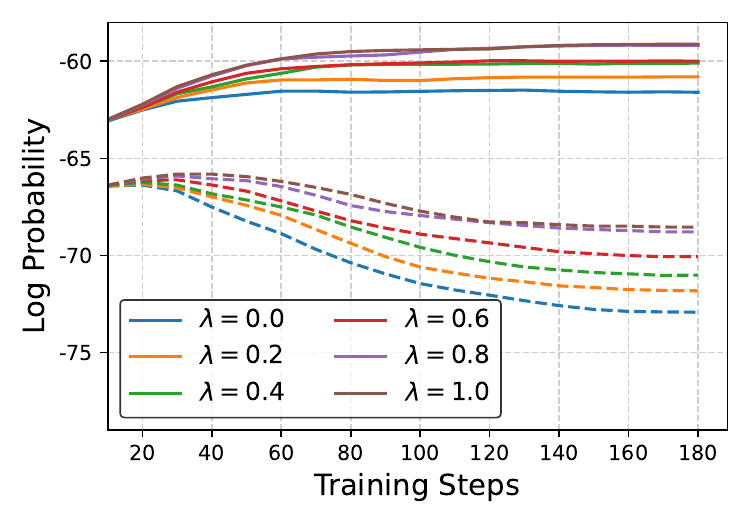}
    }%
    \subfigure[Visual contrast weight $\gamma$]{
      \label{fig:ablation_gamma}
      \includegraphics[width=0.3\linewidth]{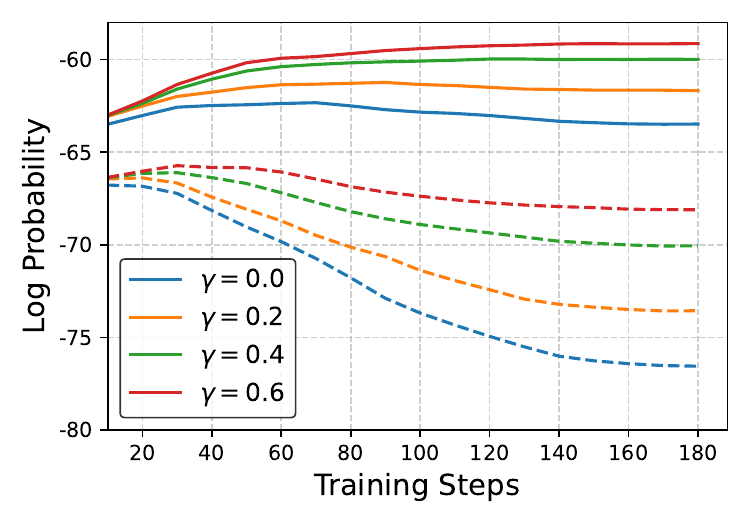}
    }
    \vspace{-8pt}
    \caption{Training dynamics of VGDPO on the probe set of LLaVA-1.5-7B with different hyperparameter settings. Solid denotes chosen, dashed denotes rejected.}
    \label{fig:ablation_hyperparameters}
\end{figure}

We study three hyperparameters of VGDPO on LLaVA-1.5-7B: the phrase similarity threshold $\eta$, the reweighting strength $\lambda$, and the visual contrast weight $\gamma$. Figure~\ref{fig:ablation_hyperparameters} shows how they affect the probe log probability curves. Table~\ref{table:ablation_gamma} reports quantitative results for $\gamma$, and Table~\ref{table:ablation_ratio} compares different ratio definitions for controlling the rejected branch. Results for $\eta$ and $\lambda$ are provided in Appendix~\ref{appendix:ablation}.

\begin{table}
  \caption{Ablation results of VGDPO with different visual contrast weights $\gamma$. The best and second-best results are highlighted in boldface and underlined, respectively.}
  \label{table:ablation_gamma}
  \centering
  \begin{adjustbox}{width=0.9\textwidth}
      \begin{tabular}{l|cccc|cc|ccc|cc}
        \toprule
        \multirow{2}{*}{VGDPO} & \multicolumn{4}{c|}{AMBER} & \multicolumn{2}{c|}{MMHal-Bench} & \multicolumn{3}{c|}{HallusionBench} & \multicolumn{2}{c}{POPE} \\ 
        \cmidrule(r){2-5} \cmidrule(r){6-7} \cmidrule(r){8-10} \cmidrule(r){11-12}
        & CHAIR$\downarrow$ &Cover$\uparrow$ &Hal$\downarrow$ & Cog$\downarrow$ & Score$\uparrow$ & Hal$\downarrow$ & qAcc$\uparrow$ & fAcc$\uparrow$ & aAcc$\uparrow$ & Adv.$\uparrow$ & All$\uparrow$ \\
        \midrule
        $\gamma=0.0$  & \textbf{2.9} & 46.2 & \textbf{13.7} & \textbf{1.1} & 2.79 & 49.0 & \textbf{3.95} & \underline{10.69} & 36.31 & 84.0 & 85.3 \\
        $\gamma=0.2$  & \underline{3.4} & 49.0 & \underline{16.0} & \underline{1.8} & \textbf{2.90} & \textbf{44.8} & 3.51 & \underline{10.69} & 35.78 & 84.2 & 85.6 \\
        \rowcolor[HTML]{ECF4FF} 
        $\gamma=0.4$  & 3.7 & \underline{49.3} & 18.0 & \underline{1.8} & \underline{2.89} & \underline{45.8} & 3.51 & \textbf{11.27} & \underline{37.11} & \textbf{84.6} & \textbf{86.2} \\
        $\gamma=0.6$  & 4.5 & \textbf{49.9} & 22.1 & 2.3 & 2.68 & 47.9 & \underline{3.73} & 10.40 & \textbf{38.44} & \underline{84.3} & \underline{86.0} \\
        \bottomrule
      \end{tabular}
  \end{adjustbox}
\end{table}

\begin{table}
  \caption{Ablation results of different definitions of $\rho_l$ in Equation~\ref{eq:beta1}. \textbf{Halluc./Visual} uses hallucination-related and visually dependent tokens over visually dependent tokens. \textbf{Halluc./All} changes the denominator to all tokens, while \textbf{Visual/All} uses visually dependent tokens over all tokens.}
  \label{table:ablation_ratio}
  \centering
  \begin{adjustbox}{width=0.9\textwidth}
      \begin{tabular}{l|cccc|cc|ccc|cc}
        \toprule
        \multirow{2}{*}{Ratio} & \multicolumn{4}{c|}{AMBER} & \multicolumn{2}{c|}{MMHal-Bench} & \multicolumn{3}{c|}{HallusionBench} & \multicolumn{2}{c}{POPE} \\ 
        \cmidrule(r){2-5} \cmidrule(r){6-7} \cmidrule(r){8-10} \cmidrule(r){11-12}
        & CHAIR$\downarrow$ &Cover$\uparrow$ &Hal$\downarrow$ & Cog$\downarrow$ & Score$\uparrow$ & Hal$\downarrow$ & qAcc$\uparrow$ & fAcc$\uparrow$ & aAcc$\uparrow$ & Adv.$\uparrow$ & All$\uparrow$ \\
        \midrule
        \rowcolor[HTML]{ECF4FF} 
        Halluc./Visual  & \textbf{3.7} & 49.3 & \underline{18.0} & \underline{1.8} & \textbf{2.89} & \textbf{45.8} & \textbf{3.51} & \textbf{11.27} & \textbf{37.11} & \underline{84.6} & \underline{86.2} \\
        Halluc./All  & \textbf{3.7} & \textbf{49.6} & \textbf{17.1} & \textbf{1.7} & \underline{2.71} & \underline{47.9} & 3.07 & \underline{10.69} & \underline{37.02} & 84.5 & 86.0 \\
        Visual/All  & \underline{3.8} & \underline{49.5} & 18.1 & 2.1 & 2.54 & 51.0 & \underline{3.29} & 10.40 & \underline{37.02} & \textbf{84.7} & \textbf{86.3} \\
        \bottomrule
      \end{tabular}
  \end{adjustbox}
\end{table}

Figure~\ref{fig:ablation_eta} shows that $\eta$ controls phrase matching strictness. Larger values mark more rejected phrases as potentially erroneous and weaken the rejected update, while smaller values may miss hallucination-related phrases. We use $\eta=0.7$ to balance localization and semantic tolerance.
Figure~\ref{fig:ablation_lambda} studies the reweighting strength $\lambda$. Smaller values preserve stronger rejection pressure, while larger values relax the rejected branch more aggressively, showing the trade-off between alleviating squeezing and maintaining discrimination. We use $\lambda=0.6$ to keep a moderate level of regularization on the rejected response.
Figure~\ref{fig:ablation_gamma} illustrates the role of the visual contrast weight $\gamma$. When $\gamma=0.0$, VGDPO removes the visual contrastive objective, and the chosen log probability rises early but later declines. This verifies the effect of the visual contrastive term. A moderate weight sustains chosen response likelihood, while too large a weight can overemphasize the auxiliary objective. Table~\ref{table:ablation_gamma} shows that $\gamma=0.4$ gives the best trade-off.

Table~\ref{table:ablation_ratio} compares different definitions of $\rho_l$ by changing the numerator or denominator in Equation~\ref{eq:rho_l}. The default \textbf{Halluc./Visual} ratio uses hallucination-related visually dependent tokens over visually dependent tokens and gives the best overall balance, especially on MMHal-Bench and HallusionBench. \textbf{Halluc./All} changes the denominator to all tokens and is competitive on AMBER, but it can dilute visually dependent errors in long responses. \textbf{Visual/All} uses visually dependent tokens over all tokens, ignores whether visual tokens are erroneous, and performs worse on most benchmarks. These results support combining hallucination localization with visual dependency when estimating squeezing risk.

\subsection{Effect of Visual Corruption Strategy}

\begin{table}
  \caption{Ablation results of mosaic granularities and visual corruption strategies. The best and second-best results within each comparison block are highlighted in boldface and underlined, respectively.}
  \label{table:visual_corruption}
  \centering
  \begin{adjustbox}{width=0.9\textwidth}
      \begin{tabular}{l|cccc|cc|ccc|cc}
        \toprule
        \multirow{2}{*}{Setting} & \multicolumn{4}{c|}{AMBER} & \multicolumn{2}{c|}{MMHal-Bench} & \multicolumn{3}{c|}{HallusionBench} & \multicolumn{2}{c}{POPE} \\
        \cmidrule(r){2-5} \cmidrule(r){6-7} \cmidrule(r){8-10} \cmidrule(r){11-12}
        & CHAIR$\downarrow$ & Cover$\uparrow$ & Hal$\downarrow$ & Cog$\downarrow$ & Score$\uparrow$ & Hal$\downarrow$ & qAcc$\uparrow$ & fAcc$\uparrow$ & aAcc$\uparrow$ & Adv.$\uparrow$ & All$\uparrow$ \\
        \midrule
        \multicolumn{12}{l}{\textit{Mosaic granularity}} \\
        $1\times1$      & \textbf{3.7} & 48.7 & \textbf{17.4} & \textbf{1.6} & \underline{2.78} & 47.9 & \underline{3.29} & 10.11 & 37.55 & \textbf{84.6} & \underline{86.1} \\
        $16\times16$    & \underline{3.8} & 49.1 & \underline{17.6} & \underline{1.7} & 2.70 & 51.0 & 2.63 & 10.11 & 36.58 & 84.4 & 85.8 \\
        \rowcolor[HTML]{ECF4FF} 
        $32\times32$    & \textbf{3.7} & 49.3 & 18.0 & 1.8 & \textbf{2.89} & \textbf{45.8} & \textbf{3.51} & \textbf{11.27} & \underline{37.11} & \textbf{84.6} & \textbf{86.2} \\
        $64\times64$    & \underline{3.8} & \textbf{50.2} & 18.9 & 2.0 & 2.70 & 50.0 & \textbf{3.51} & \underline{10.98} & \textbf{37.99} & \underline{84.5} & 86.0 \\
        $128\times128$  & 3.9 & \underline{49.7} & 19.1 & 2.1 & 2.77 & \underline{46.9} & 3.07 & 10.69 & \underline{37.11} & \underline{84.5} & \underline{86.1} \\
        \midrule
        \multicolumn{12}{l}{\textit{Corruption strategy}} \\
        \rowcolor[HTML]{ECF4FF}
        Mosaic & 3.7 & \textbf{49.3} & 18.0 & 1.8 & \underline{2.89} & 45.8 & \textbf{3.51} & \textbf{11.27} & \textbf{37.11} & \textbf{84.6} & \textbf{86.2} \\
        Blur   & \textbf{3.2} & 47.3 & \textbf{14.2} & \textbf{1.3} & \textbf{2.91} & \textbf{43.8} & 3.29 & 9.82 & 36.75 & \underline{84.4} & \underline{85.7} \\
        Noise  & \underline{3.3} & \underline{48.8} & \underline{15.4} & \underline{1.5} & 2.85 & \underline{44.8} & \textbf{3.51} & \textbf{11.27} & \textbf{37.11} & 84.2 & 85.6 \\
        \bottomrule
      \end{tabular}
  \end{adjustbox}
\end{table}

\begin{figure}
    \centering
    \subfigure[Original]{
        \includegraphics[width=0.16\linewidth]{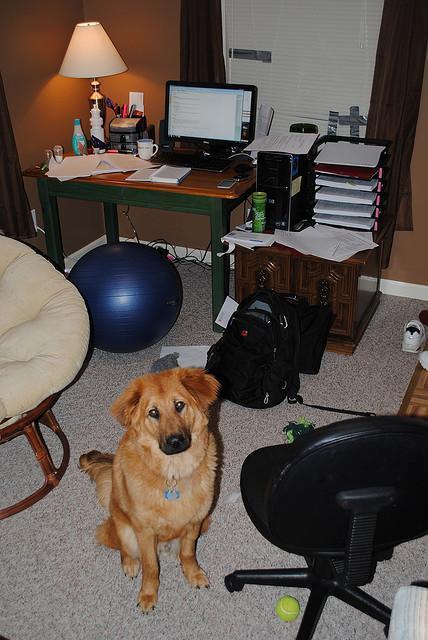}
    }%
    \subfigure[1$\times$1]{
        \includegraphics[width=0.16\linewidth]{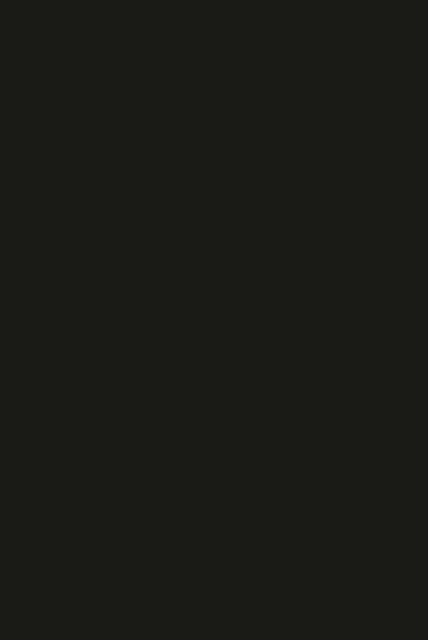}
        
    }%
    \subfigure[16$\times$16]{
        \includegraphics[width=0.16\linewidth]{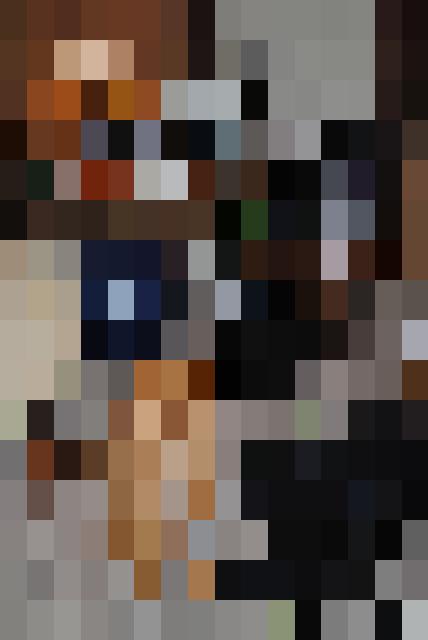}
    }%
    \subfigure[32$\times$32]{
        \includegraphics[width=0.16\linewidth]{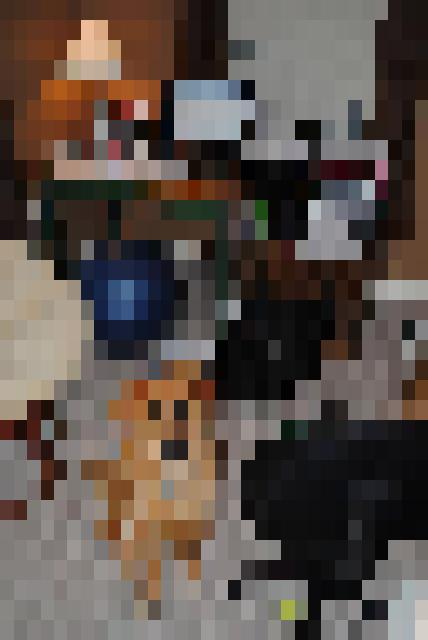}
    }%
    \subfigure[64$\times$64]{
        \includegraphics[width=0.16\linewidth]{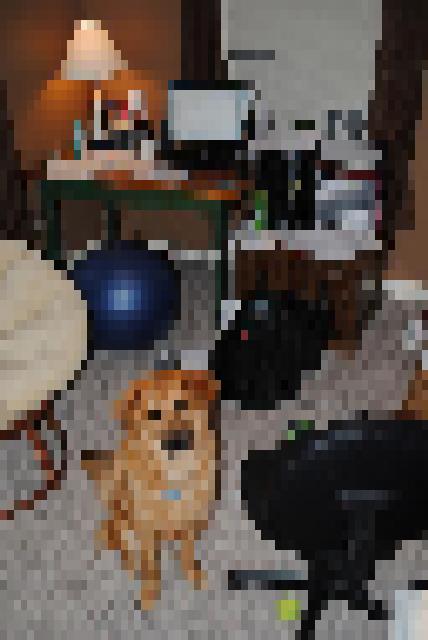}
    }%
    \subfigure[128$\times$128]{
        \includegraphics[width=0.16\linewidth]{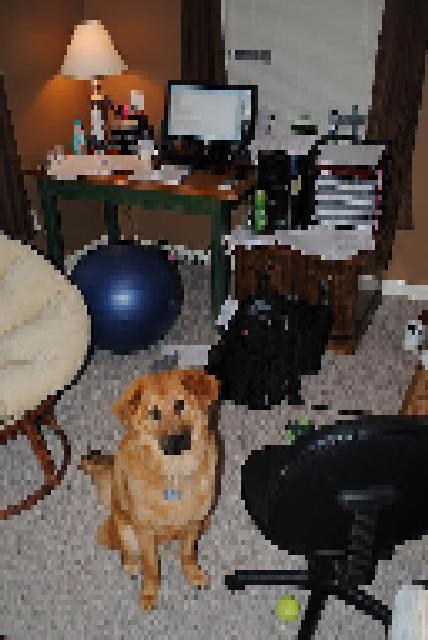}
    }
    \caption{Original image and mosaic images with different granularities.}
    \label{fig:image_sample}

\end{figure}

\begin{figure}[t]
    \centering
    \begin{minipage}[t]{0.40\linewidth}
        \vspace{0pt}
        \centering
        \includegraphics[width=\linewidth]{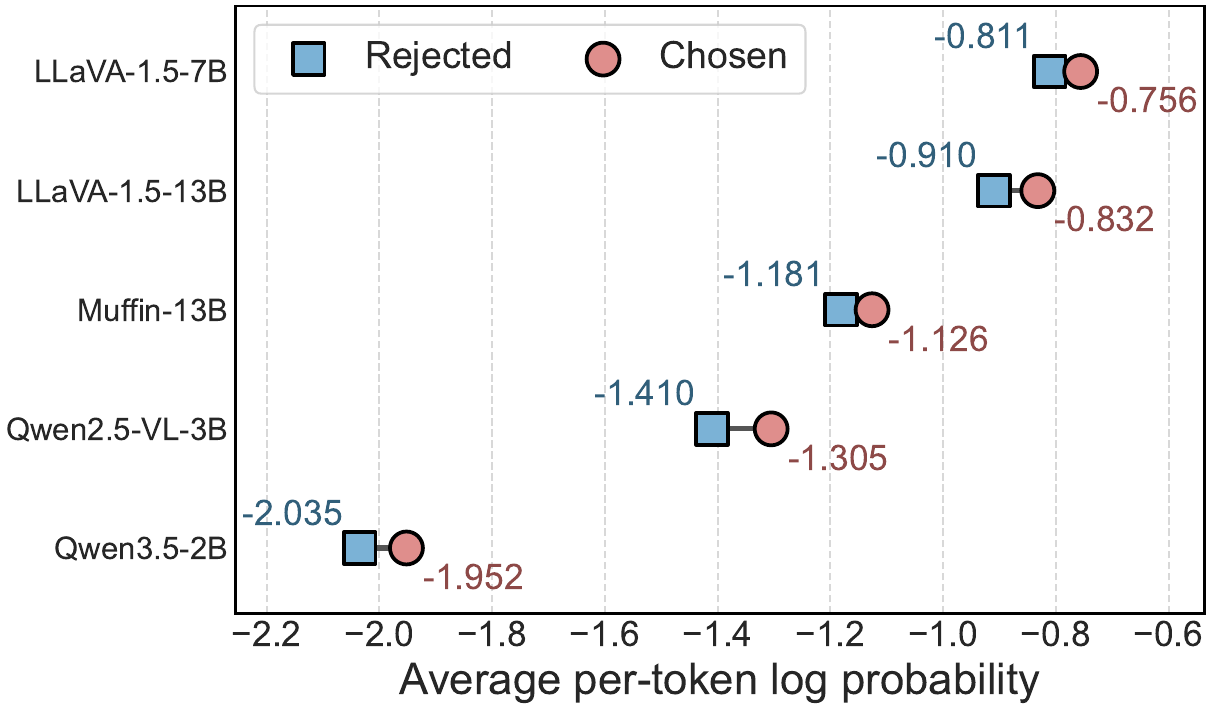}
        \caption{Per-token log probabilities of preference responses across five models.}
        \label{fig:logprob}
    \end{minipage}\hfill%
    \begin{minipage}[t]{0.58\linewidth}
        \vspace{-5pt}
        \centering
        \subfigure[Original]{%
            \includegraphics[width=0.23\linewidth]{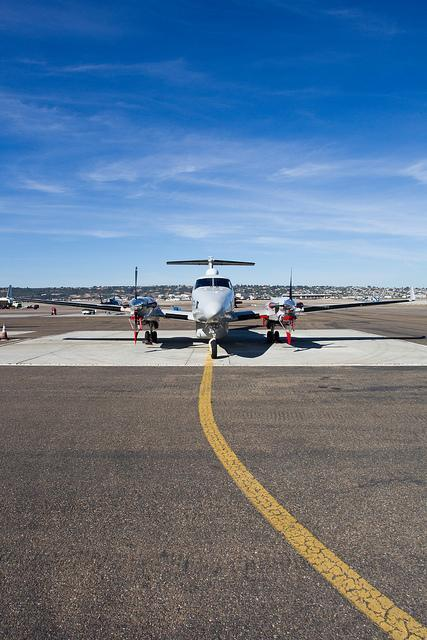}%
        }\hfill%
        \subfigure[Mosaic]{%
            \includegraphics[width=0.23\linewidth]{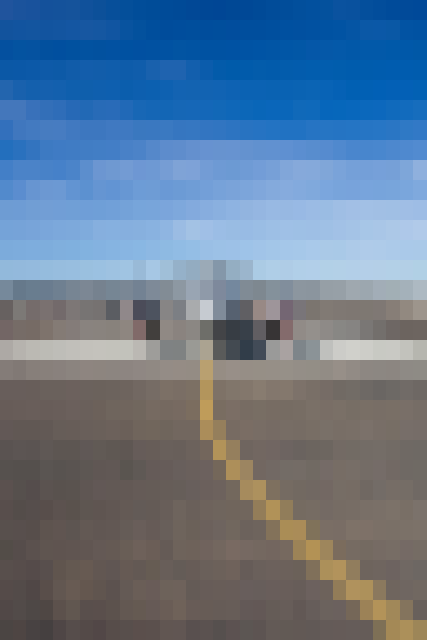}%
        }\hfill%
        \subfigure[Blur]{%
            \includegraphics[width=0.23\linewidth]{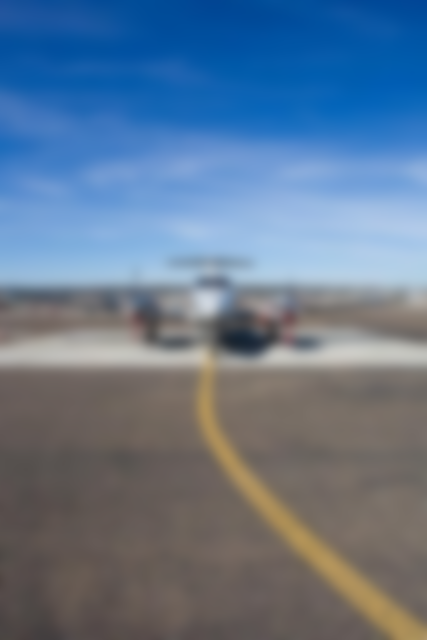}%
        }\hfill%
        \subfigure[Noise]{%
            \includegraphics[width=0.23\linewidth]{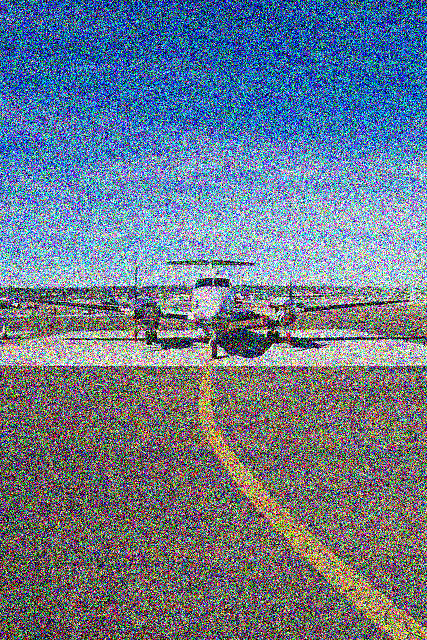}%
        }
        \caption{Examples of the original image and different visual corruptions.}
        \label{fig:mosaic_examples}
    \end{minipage}
\end{figure}

We first study how mosaic granularity affects visual dependency estimation. Figure~\ref{fig:image_sample} shows the corrupted images under different granularities. The amount of removed visual detail directly affects which tokens are identified as visually dependent. The upper block of Table~\ref{table:visual_corruption} reports the results.

Very coarse corruption such as $1\times1$ and $16\times16$ removes too much visual information. Many tokens then become sensitive to the corrupted image, and the dependency signal loses selectivity. Very fine corruption such as $64\times64$ and $128\times128$ leaves the corrupted image too similar to the original, making it hard to detect tokens that rely on fine-grained visual evidence. The $32\times32$ setting gives the best overall balance across benchmarks. It preserves coarse layout while removing enough local detail to identify visually dependent tokens, yielding the strongest MMHal-Bench and POPE results while remaining competitive on AMBER.

To test robustness to the corruption choice, we replace the default $32\times32$ mosaic with Gaussian blur and Gaussian noise at severity level 5 following ImageNet-C~\cite{hendrycks2018benchmarking}, as illustrated in Figure~\ref{fig:mosaic_examples}. The lower block of Table~\ref{table:visual_corruption} shows comparable overall performance across all three strategies, with blur and noise further improving several hallucination metrics. This confirms that VGDPO remains stable across different corruption operators. We use mosaic by default because it is simple to apply and control while preserving coarse layout and removing local visual details.

\subsection{Reversed Reweighting Analysis}

\begin{figure}
    \centering
    \subfigure[LLaVA-1.5-7B]{
      \label{fig:probe_data_llava7b_reversed}
      \includegraphics[width=0.3\linewidth]{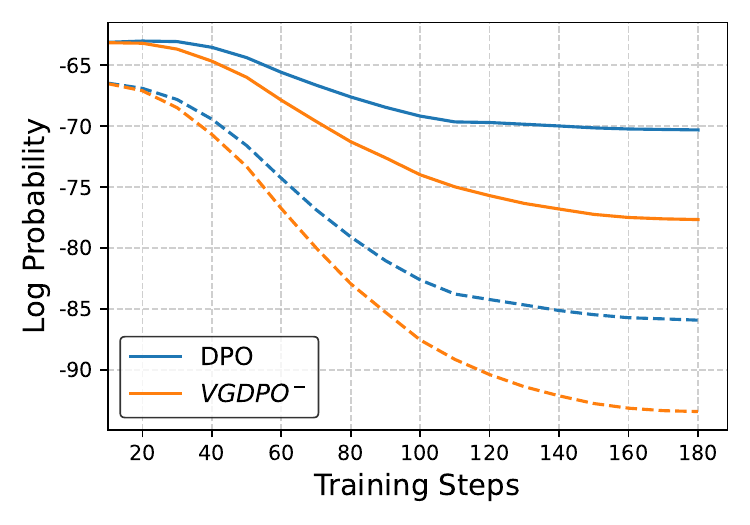}
    }%
    \subfigure[LLaVA-1.5-13B]{
      \label{fig:probe_data_llava13b_reversed}
      \includegraphics[width=0.3\linewidth]{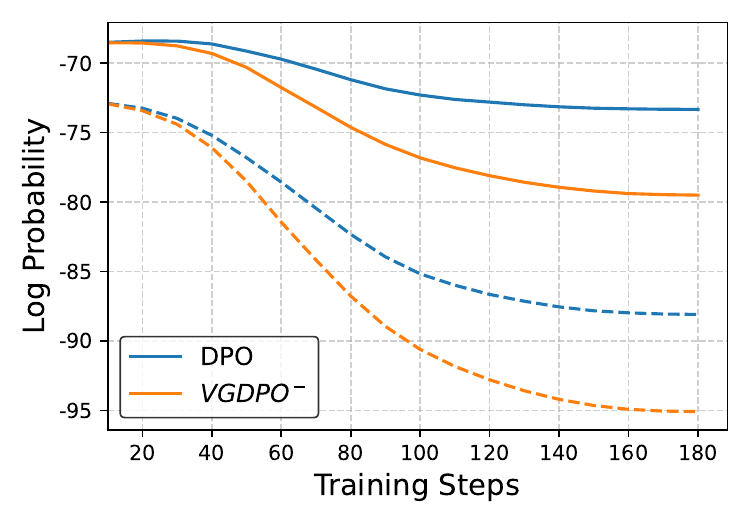}
    }%
    \subfigure[Muffin-13B]{
      \label{fig:probe_data_muffin_reversed}
      \includegraphics[width=0.3\linewidth]{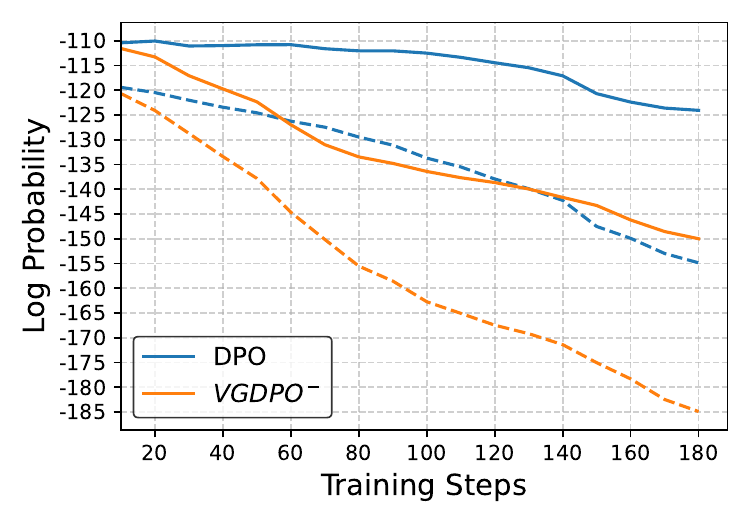}
    }
    \caption{Training dynamics on the probe set under DPO and VGDPO$^-$ across three backbones. Solid denotes chosen, dashed denotes rejected.}
    \label{fig:probe_data_reversed}
\end{figure}

Our method assumes that visually dependent hallucination-related rejected content has higher squeezing risk and should receive weaker negative updates. To directly test this assumption, we construct a reversed variant of VGDPO by changing the sign in Equation~\ref{eq:beta1}:
\begin{equation}
\beta_l^- = \beta(1\textcolor{red}{\textbf{+}}\lambda\rho_l).
\end{equation}
Unlike VGDPO, this variant increases the negative coefficient for rejected responses with larger hallucination ratios. It intentionally strengthens the update that VGDPO relaxes. Since this comparison focuses on the rejected branch, we do not include the visual contrastive objective. Figure~\ref{fig:probe_data_reversed} shows the log probability curves under DPO and this reversed variant. We denote this variant as VGDPO$^-$. Table~\ref{table:reversed_vgdpo_results} reports the corresponding benchmark results with full VGDPO included for comparison.

\begin{wraptable}{r}{0.56\textwidth}
  \vspace{-10pt}
  \centering
  \caption{DPO, VGDPO$^-$, and VGDPO results.}
  \vspace{5pt}
  \label{table:reversed_vgdpo_results}
  \begin{adjustbox}{width=0.58\textwidth}
    \begin{tabular}{ll|ccc|c}
      \toprule
      \multirow{2}{*}{Backbone} & \multirow{2}{*}{Algo.} & \multicolumn{3}{c|}{AMBER} & \multicolumn{1}{c}{MMHal} \\ 
      \cmidrule(r){3-5} \cmidrule(r){6-6}
      & & CHAIR$\downarrow$ & Cover$\uparrow$ & Hal$\downarrow$ & Hal$\downarrow$ \\
      \midrule
      \multirow{3}{*}{LLaVA-1.5-7B} & DPO & 2.8 & 45.0 & 14.0 & 47.9 \\
      & VGDPO$^-$ 
      & $2.9_{\textcolor{red}{(+0.1)}}$ 
      & $43.0_{\textcolor{red}{(-2.0)}}$ 
      & $14.1_{\textcolor{red}{(+0.1)}}$ 
      & $51.0_{\textcolor{red}{(+3.1)}}$ \\
      & \cellcolor[HTML]{ECF4FF} VGDPO
      & \cellcolor[HTML]{ECF4FF} $3.7_{\textcolor{red}{(+0.9)}}$
      & \cellcolor[HTML]{ECF4FF} $49.3_{\textcolor{deepgreen}{(+4.3)}}$
      & \cellcolor[HTML]{ECF4FF} $18.0_{\textcolor{red}{(+4.0)}}$
      & \cellcolor[HTML]{ECF4FF} $45.8_{\textcolor{deepgreen}{(-2.1)}}$ \\
      \midrule
      \multirow{3}{*}{LLaVA-1.5-13B} & DPO & 3.4 & 45.2 & 14.8 & 44.8 \\
      & VGDPO$^-$ 
      & $3.2_{\textcolor{deepgreen}{(-0.2)}}$ 
      & $44.5_{\textcolor{red}{(-0.7)}}$ 
      & $15.0_{\textcolor{red}{(+0.2)}}$ 
      & $46.9_{\textcolor{red}{(+2.1)}}$ \\
      & \cellcolor[HTML]{ECF4FF} VGDPO
      & \cellcolor[HTML]{ECF4FF} $3.1_{\textcolor{deepgreen}{(-0.3)}}$
      & \cellcolor[HTML]{ECF4FF} $48.2_{\textcolor{deepgreen}{(+3.0)}}$
      & \cellcolor[HTML]{ECF4FF} $15.9_{\textcolor{red}{(+1.1)}}$
      & \cellcolor[HTML]{ECF4FF} $42.7_{\textcolor{deepgreen}{(-2.1)}}$ \\
      \midrule
      \multirow{3}{*}{Muffin-13B} & DPO & 7.4 & 50.5 & 31.4 & 58.0 \\
      & VGDPO$^-$ 
      & $8.8_{\textcolor{red}{(+1.4)}}$ 
      & $51.2_{\textcolor{deepgreen}{(+0.7)}}$ 
      & $38.7_{\textcolor{red}{(+7.3)}}$ 
      & $63.5_{\textcolor{red}{(+5.5)}}$ \\
      & \cellcolor[HTML]{ECF4FF} VGDPO
      & \cellcolor[HTML]{ECF4FF} $6.9_{\textcolor{deepgreen}{(-0.5)}}$
      & \cellcolor[HTML]{ECF4FF} $50.5_{\textcolor{deepgreen}{(+0.0)}}$
      & \cellcolor[HTML]{ECF4FF} $29.8_{\textcolor{deepgreen}{(-1.6)}}$
      & \cellcolor[HTML]{ECF4FF} $51.0_{\textcolor{deepgreen}{(-7.0)}}$ \\
      \bottomrule
    \end{tabular}
  \end{adjustbox}
  \vspace{-8pt}
\end{wraptable}

Figure~\ref{fig:probe_data_reversed} shows that VGDPO$^-$ makes the log probabilities of both chosen and rejected responses decrease more strongly than vanilla DPO. This suggests that increasing the negative coefficient on visually dependent hallucination-related content amplifies the \emph{squeezing effect}. Table~\ref{table:reversed_vgdpo_results} gives a consistent message at the benchmark level. As the training data become more off-policy from LLaVA-1.5-7B to Muffin-13B, squeezing is more likely to occur, and VGDPO shows a clearer advantage. It lowers MMHal-Bench hallucination across all backbones and improves AMBER hallucination metrics in the most off-policy Muffin-13B setting, supporting our design choice of relaxing negative updates for responses with higher squeezing risk.

\subsection{General Multimodal Evaluation}

\begin{wraptable}{r}{0.56\textwidth}
  \vspace{-10pt}
  \centering
  \caption{Results on multimodal benchmarks.}
  \vspace{5pt}
  \label{table:general_multimodal}
  \begin{adjustbox}{width=0.58\textwidth}
    \begin{tabular}{l|c|c|c|c}
      \toprule
      Method & MMBench & MM-Vet & LLaVA-Bench & MME \\
      \midrule
      LLaVA-1.5-7B & 65.2 & 31.5 & 60.7 & 1784.1 \\
      +DPO & 66.3 & 31.6 & 65.1 & \textbf{1793.3} \\
      \rowcolor[HTML]{ECF4FF} 
      +VGDPO & \textbf{66.4} & \textbf{35.3} & \textbf{65.7} & 1787.4 \\
      \bottomrule
    \end{tabular}
  \end{adjustbox}
  \vspace{-5pt}
\end{wraptable}

We further evaluate whether hallucination mitigation affects general multimodal capabilities on four benchmarks: MMBench~\cite{liu2024mmbench}, MM-Vet~\cite{yu2024mmvet}, LLaVA-Bench~\cite{liu2023visual}, and MME~\cite{fu2026mme}. As shown in Table~\ref{table:general_multimodal}, VGDPO improves the LLaVA-1.5-7B backbone on the first three benchmarks, while remaining competitive with DPO on MME. These results show that alleviating squeezing preserves general multimodal performance. They also suggest that the benefits of VGDPO extend beyond hallucination-specific evaluation.

%% file: sec/5_conclusion.tex
\section{Conclusion}

This paper studied the \emph{squeezing effect} in multimodal DPO, where preference optimization can reduce the likelihood of both chosen and rejected responses and shift probability mass toward language priors rather than visual evidence. We proposed VGDPO, which estimates the squeezing risk of rejected responses from visual dependency and hallucination localization, then relaxes high-risk rejected updates and adds a visual contrastive objective for chosen responses. Experiments on four hallucination benchmarks and five MLLM backbones spanning three model families show that VGDPO improves DPO training dynamics and achieves a better balance between hallucination reduction and response informativeness.

\vspace{-5pt}
\paragraph{Limitations.}
\label{sec:limitations}
Despite its effectiveness, VGDPO still has several limitations. The response-specific mean threshold is purely relative, so a response with uniformly low visual dependency may still assign some tokens above the mean due to minor noise. A hybrid threshold with an absolute lower bound may better avoid over-relaxing such cases. The phrase-level hallucination localization module relies on the chosen response as a semantic reference, so brief or incomplete chosen responses may omit valid details, produce false positives, and favor overly concise outputs, introducing a faithfulness--informativeness trade-off. Future work can explore stronger visual consistency matching methods and more localized visual~interventions.

%% file: sec/X_suppl.tex


\section{Related Work}

\subsection{Multimodal Hallucination Mitigation}

Direct Preference Optimization (DPO)~\cite{rafailov2023direct} has been widely used to reduce hallucination in Multimodal Large Language Models (MLLMs). One line of work focuses on preference data construction. RLHF-V~\cite{yu2024rlhf} uses human annotation to revise erroneous model responses and build preference pairs. RLAIF-V~\cite{yu2025rlaif} reduces annotation cost with an automatic pipeline that uses open source MLLMs to generate and filter preference data. TPR~\cite{he2025systematic} constructs preference pairs at the semantic topic level through clustering and rewriting, which provides more informative preference supervision.

Another line of work modifies the preference optimization objective for multimodal alignment. For example, mDPO~\cite{wang2024mdpo} adds visual contrast and anchor terms to facilitate visual discrimination and regularize the implicit reward of the chosen response. CHiP~\cite{fu2025chip} uses preference signals at multiple granularities to improve cross-modal alignment. SymMPO~\cite{liu2025mitigating} studies the inconsistency in multimodal DPO and introduces symmetric image-response pairs. SCPO~\cite{li2025mitigating} builds preference data with different difficulty levels and uses curriculum-based preference alignment. Methods with anchor terms~\cite{wang2024mdpo, yang2025mitigating, liu2025mitigating, li2026iris} study a related but different training issue: the chosen implicit reward can decrease together with the rejected implicit reward. These methods stabilize the chosen side relative to the reference model, but they mainly improve implicit reward and do not directly address the decline of chosen log probability or the excessive negative update on visually mismatched rejected responses. VCD~\cite{leng2024mitigating} compares model distributions under original and degraded images to adjust next-token logits during inference. VGDPO connects multimodal squeezing dynamics to content-aware risk estimation and selective rejected-side optimization by combining offline visual contrast with phrase-level hallucination localization, while using standard decoding after training.

\subsection{Preference Optimization under Policy Mismatch}

Existing studies~\cite{schulman2017proximal, shao2024deepseekmath, agarwal2024policy, lu2025onpolicydistillation, ma2026happy++} show that the data distribution and sampling policy strongly affect preference optimization. Online methods collect new preference labels during training, while offline methods learn from a fixed preference dataset. On-policy methods optimize responses sampled from the current policy, while off-policy methods use responses generated by a different behavior policy. Standard DPO is usually offline and off-policy. The preference labels and responses are fixed before training, and the optimized policy gradually moves away from the policy that generated the data. This mismatch can make static preference pairs less effective as training proceeds~\cite{xiong2023iterative}.

Several methods try to reduce this mismatch by moving training closer to an on-policy process. For example, OAIF~\cite{guo2024direct} uses an LLM judge to compare responses sampled from the current model and produce preference labels during training. OFS-DPO~\cite{qi2024online} uses fast and slow modules to adapt to newly sampled data while reducing forgetting. In the multimodal setting, Yu et al.~\cite{yu2026optimizing} construct preference pairs from sampled responses during training. OPA-DPO~\cite{yang2025mitigating} adds an early SFT stage to facilitate on-policy alignment. These methods can improve alignment, but they often need extra sampling, judging, or training stages.

The \emph{squeezing effect}~\cite{ren2025learning} gives another view of why off-policy DPO can fail. With a softmax output head, strong negative gradients on low confidence rejected responses can push probability mass toward high confidence outputs. As a result, the log probabilities of both chosen and rejected responses may decrease. This effect is related to policy mismatch because fixed rejected responses can become lower confidence samples as the current policy moves away from the behavior policy. VPO~\cite{wang2025vpo} addresses this issue in text reasoning tasks by constraining the negative gradient according to $\mathcal{V}$-usable information, while CW-DPO~\cite{zhang2025learning} cools VLM negatives according to their average token log probability. VPO targets text reasoning, while CW-DPO reweights by confidence without explicitly modeling visual evidence or hallucination degree. VGDPO estimates rejected-side squeezing risk from visual dependency and hallucination localization to guide selective negative updates.

\section{Gradient Analysis of VGDPO}
\label{appendix:gradient}

We analyze the gradients of VGDPO to clarify two design choices. The first is why VGDPO reweights the rejected branch. The second is how the visual contrastive term supplies additional chosen response supervision while contrasting the original and corrupted images.

\subsection{Gradient Analysis of the Visual Guided Preference Loss}

We analyze how constraining the rejected branch affects both branches. Given image $m$, text query $x$, chosen response $y_w$, and rejected response $y_l$, define
\begin{equation}
r = \beta\log\frac{\pi_\theta(y_w \mid m,x)}{\pi_{\mathrm{ref}}(y_w \mid m,x)}
-
\beta (1-w)\log\frac{\pi_\theta(y_l \mid m,x)}{\pi_{\mathrm{ref}}(y_l \mid m,x)},
\end{equation}
and
\begin{equation}
\mathcal{L} = -\log \sigma(r),
\end{equation}
where $w\in(0,1)$ controls the negative coefficient of the rejected branch. For the chosen response, taking the derivative gives
\begin{equation}
\frac{\partial \mathcal{L}}{\partial \pi_\theta(y_w \mid m,x)}
=
\frac{\partial \mathcal{L}}{\partial r}
\cdot
\frac{\partial r}{\partial \pi_\theta(y_w \mid m,x)}
=
(\sigma(r)-1)\cdot \frac{\beta}{\pi_\theta(y_w \mid m,x)}.
\end{equation}
For the rejected response, we have
\begin{equation}
\frac{\partial \mathcal{L}}{\partial \pi_\theta(y_l \mid m,x)}
=
\frac{\partial \mathcal{L}}{\partial r}
\cdot
\frac{\partial r}{\partial \pi_\theta(y_l \mid m,x)}
=
(1-\sigma(r))\cdot \frac{\beta(1-w)}{\pi_\theta(y_l \mid m,x)}.
\end{equation}

The chosen-branch derivative is negative, so gradient descent increases the chosen response probability, while the rejected-branch derivative is positive and decreases the rejected response probability. Let $\Delta_l=\log\frac{\pi_\theta(y_l \mid m,x)}{\pi_{\mathrm{ref}}(y_l \mid m,x)}$. For low-confidence rejected samples, $\Delta_l$ is usually negative, and introducing $w$ changes the margin from the DPO value $r_{\mathrm{DPO}}$ to $r=r_{\mathrm{DPO}}+\beta w\Delta_l<r_{\mathrm{DPO}}$. Since $\sigma(\cdot)$ is increasing, the factor $1-\sigma(r)$ becomes larger, which enlarges the magnitude of the chosen derivative and gives stronger positive supervision to $y_w$.

At the same time, the rejected branch is multiplied by the explicit coefficient $\beta(1-w)$. This coefficient directly relaxes the negative update on $y_l$, preventing low-confidence rejected responses from receiving overly large negative gradients that can trigger squeezing. The full rejected gradient also contains the sigmoid factor $1-\sigma(r)$, so the final magnitude is determined by both terms. Since the sigmoid factor is bounded and changes smoothly, its increase only partially offsets the linear reduction induced by $1-w$. The key effect is that the harmful negative branch is explicitly constrained, while the chosen branch can receive a stronger positive update. A very large constraint may weaken preference discrimination, so the constraint should be applied selectively rather than~uniformly.

This analysis matches the multimodal motivation. Not all rejected content should receive the same negative update. If a rejected response has a high proportion of visually dependent hallucination-related content, it has higher squeezing risk and should receive stronger relaxation of the negative update on the rejected branch. If this proportion is low, the squeezing risk is weaker and the model should still learn to distinguish the rejected response from the chosen one. In the main paper, $\beta_l^-$ implements this idea by setting the rejected branch coefficient according to the hallucination ratio of visually dependent tokens.

\subsection{Gradient Analysis of the Visual Contrastive Loss}

The visual contrastive objective is introduced for a different but related reason. Reweighting the rejected branch can alleviate squeezing, but it may not provide enough direct supervision for the chosen response. The visual contrastive term adds another gradient that increases the chosen response probability under the original image and contrasts it with the corrupted image.

We write the visual contrastive loss as
\begin{equation}
\mathcal{L}_{\mathrm{VC}}
=
-\log \sigma(r_v),
\end{equation}
where
\begin{equation}
r_v
=
\beta\log\frac{\pi_\theta(y_w\mid m,x)}{\pi_{\mathrm{ref}}(y_w\mid m,x)}
-
\beta(1-v)\log\frac{\pi_\theta(y_w\mid m',x)}{\pi_{\mathrm{ref}}(y_w\mid m',x)}.
\end{equation}
Here $m$ is the original image, $m'$ is the corrupted image, and $v\in(0,1)$ controls the negative coefficient of the corrupted-image branch. The objective prefers the chosen response under the original image over the same response under the corrupted image.

For the original-image branch, taking the derivative gives
\begin{equation}
\frac{\partial \mathcal{L}_{\mathrm{VC}}}{\partial \pi_\theta(y_w\mid m,x)}
=
(\sigma(r_v)-1)\cdot\frac{\beta}{\pi_\theta(y_w\mid m,x)}.
\end{equation}
For the corrupted-image branch, we have
\begin{equation}
\frac{\partial \mathcal{L}_{\mathrm{VC}}}{\partial \pi_\theta(y_w\mid m',x)}
=
(1-\sigma(r_v))\cdot\frac{\beta(1-v)}{\pi_\theta(y_w\mid m',x)}.
\end{equation}

The original-image gradient has the same direction as the chosen branch in the visual guided preference loss, so it supplies additional positive supervision for $y_w$. The corrupted-image branch suppresses the same response when visual evidence is removed, which encourages the model to distinguish intact visual input from degraded visual input. Meanwhile, this branch is explicitly multiplied by $\beta(1-v)$, so increasing $v$ relaxes the negative update on the corrupted-image branch and avoids overly strong suppression under a low-confidence corrupted visual condition.

Together, the visual guided DPO term and the visual contrastive term are complementary. The former relaxes harmful negative updates on rejected responses, while the latter supplements the chosen response gradient and improves sensitivity to visual evidence.

\section{Experimental Details}
\label{appendix:experimental_details}

\paragraph{Backbones.}
We evaluate VGDPO on five backbones: LLaVA-1.5-7B, LLaVA-1.5-13B~\cite{liu2023visual}, Muffin-13B~\cite{yu2023reformulating}, Qwen2.5-VL-3B~\cite{bai2025qwen25vl} and Qwen3.5-2B~\cite{bai2025qwen3}. Specifically, LLaVA-1.5 uses CLIP ViT-L-336px~\cite{radford2021learning} as the vision encoder and Vicuna~\cite{zheng2023judging, vicuna2023} as the language backbone. Muffin-13B uses BEiT-3~\cite{bao2021beit, wang2023image} as the vision encoder and Vicuna-13B as the language backbone. These five backbones cover different model sizes and vision-language architectures, allowing us to evaluate the effectiveness and robustness of VGDPO across diverse multimodal settings.

\paragraph{Baseline Implementations.}
For the controlled baselines, DPO and Anchor use the same training setting as VGDPO, including $\beta=0.1$, a learning rate of $1\times10^{-6}$, a batch size of 64, and 2 training epochs. For CW-DPO, we implement its two-stage procedure on the same 6k training data following the original paper: stage 1 smoothing SFT for 2 epochs, followed by stage 2 confidence-weighted DPO for another 2 epochs. The DPO training hyperparameters in stage 2 are the same as VGDPO.

\paragraph{Benchmarks.}
We evaluate on four multimodal hallucination benchmarks. \textbf{1) AMBER}~\cite{wang2023amber} provides object annotations for 1,004 images. We report object hallucination (CHAIR), coverage, response level hallucination, and cognitive hallucination. \textbf{2) MMHal-Bench}~\cite{sun2024aligning} contains 96 images across 12 categories. We report information score and hallucination rate, evaluated by GPT 4.1~\cite{achiam2023gpt}. \textbf{3) HallusionBench}~\cite{guan2024hallusionbench} evaluates visual illusion and knowledge hallucination with 346 images and 1,129 prompts. We report question level accuracy (qAcc), figure level accuracy (fAcc), and overall accuracy (aAcc), using GPT 4.1 mini~\cite{achiam2023gpt} to reduce API cost. \textbf{4) POPE}~\cite{li2023evaluating} is a binary object hallucination benchmark. We report adversarial set accuracy and overall accuracy.

\section{Additional Ablation Results}
\label{appendix:ablation}

\begin{table}
  \caption{Ablation results of VGDPO with different similarity thresholds $\eta$. The best and second-best results are highlighted in boldface and underlined, respectively.}
  \label{table:ablation_eta}
  \centering
  \begin{adjustbox}{width=\textwidth}
      \begin{tabular}{l|cccc|cc|ccc|cc}
        \toprule
        \multirow{2}{*}{VGDPO} & \multicolumn{4}{c|}{AMBER} & \multicolumn{2}{c|}{MMHal-Bench} & \multicolumn{3}{c|}{HallusionBench} & \multicolumn{2}{c}{POPE} \\ 
        \cmidrule(r){2-5} \cmidrule(r){6-7} \cmidrule(r){8-10} \cmidrule(r){11-12}
        & CHAIR$\downarrow$ &Cover$\uparrow$ &Hal$\downarrow$ & Cog$\downarrow$ & Score$\uparrow$ & Hal$\downarrow$ & qAcc$\uparrow$ & fAcc$\uparrow$ & aAcc$\uparrow$ & Adv.$\uparrow$ & All$\uparrow$ \\
        \midrule
        $\eta=0.6$  & \textbf{3.7} & 49.0 & \textbf{17.7} & \textbf{1.8} & \underline{2.77} & \underline{49.0} & \textbf{3.73} & 10.40 & \textbf{38.26} & 84.1 & 85.4 \\
        \rowcolor[HTML]{ECF4FF} 
        $\eta=0.7$  & \textbf{3.7} & 49.3 & \underline{18.0} & \textbf{1.8} & \textbf{2.89} & \textbf{45.8} & \underline{3.51} & \textbf{11.27} & \underline{37.11} & \underline{84.6} & \underline{86.2} \\
        $\eta=0.8$  & \underline{4.0} & \textbf{49.6} & 19.4 & \underline{2.0} & 2.70 & 50.0 & 3.29 & 9.53 & 36.66 & \textbf{84.7} & \textbf{86.3} \\
        $\eta=0.9$  & \underline{4.0} & \underline{49.5} & 19.5 & \underline{2.0} & 2.66 & 52.1 & \underline{3.51} & \underline{10.98} & 36.75 & 84.4 & 85.8 \\
        \bottomrule
      \end{tabular}
  \end{adjustbox}
\end{table}

\begin{table}
  \caption{Ablation results of VGDPO with different reweighting strengths $\lambda$. The best and second best results are highlighted in boldface and underlined, respectively.}
  \label{table:ablation_lambda}
  \centering
  \begin{adjustbox}{width=\textwidth}
      \begin{tabular}{l|cccc|cc|ccc|cc}
        \toprule
        \multirow{2}{*}{VGDPO} & \multicolumn{4}{c|}{AMBER} & \multicolumn{2}{c|}{MMHal-Bench} & \multicolumn{3}{c|}{HallusionBench} & \multicolumn{2}{c}{POPE} \\ 
        \cmidrule(r){2-5} \cmidrule(r){6-7} \cmidrule(r){8-10} \cmidrule(r){11-12}
        & CHAIR$\downarrow$ &Cover$\uparrow$ &Hal$\downarrow$ & Cog$\downarrow$ & Score$\uparrow$ & Hal$\downarrow$ & qAcc$\uparrow$ & fAcc$\uparrow$ & aAcc$\uparrow$ & Adv.$\uparrow$ & All$\uparrow$ \\
        \midrule
        $\lambda=0.0$  & \textbf{3.3} & 48.7 & \textbf{15.8} & \textbf{1.4} & 2.76 & 49.0 & 2.85 & 10.11 & 36.75 & 84.2 & 85.8 \\
        $\lambda=0.2$  & 3.9 & 49.0 & \underline{17.5} & \underline{1.7} & 2.66 & 50.0 & \underline{3.07} & 10.40 & 37.02 & 84.0 & 85.3 \\
        $\lambda=0.4$  & \underline{3.7} & \underline{49.7} & 17.7 & 1.8 & \underline{2.81} & \underline{46.9} & \textbf{3.51} & 10.11 & 37.11 & \textbf{84.6} & \underline{86.1} \\
        \rowcolor[HTML]{ECF4FF} 
        $\lambda=0.6$  & \underline{3.7} & 49.3 & 18.0 & 1.8 & \textbf{2.89} & \textbf{45.8} & \textbf{3.51} & \textbf{11.27} & 37.11 & \textbf{84.6} & \textbf{86.2} \\
        $\lambda=0.8$  & \underline{3.7} & \textbf{49.8} & 18.4 & 1.8 & 2.69 & 49.0 & \underline{3.07} & 10.40 & \underline{37.46} & \underline{84.3} & 85.7 \\
        $\lambda=1.0$  & 4.5 & \underline{49.7} & 21.2 & 2.3 & 2.79 & 49.0 & \underline{3.07} & \underline{10.69} & \textbf{37.64} & \textbf{84.6} & \underline{86.1} \\
        \bottomrule
      \end{tabular}
  \end{adjustbox}
\end{table}

Tables~\ref{table:ablation_eta} and~\ref{table:ablation_lambda} give the full quantitative ablation results for the similarity threshold $\eta$ and the reweighting strength $\lambda$. All experiments use LLaVA-1.5-7B and follow the same training setup as the main experiments. These two hyperparameters affect different parts of VGDPO: $\eta$ determines which rejected phrases are treated as potentially erroneous, while $\lambda$ controls how strongly the detected risk changes the negative coefficient.

Table~\ref{table:ablation_eta} shows that $\eta$ controls the strictness of phrase matching. A smaller value such as $0.6$ marks fewer phrases as potentially erroneous, so the method behaves closer to vanilla DPO and may miss some hallucination-related phrases. A larger value such as $0.9$ marks more phrases as potentially erroneous and relaxes the rejected branch more often, which can weaken hallucination suppression. The best overall result appears at $\eta=0.7$, where hallucination localization and semantic tolerance are better balanced.

Table~\ref{table:ablation_lambda} shows the effect of $\lambda$. A smaller value such as $0.0$ keeps $\beta_l^-$ larger and preserves stronger suppression of rejected responses, which is useful for low-risk rejected samples but may be insufficient for high-risk rejected samples. A larger value such as $1.0$ reduces the negative coefficient more aggressively, which can protect high-risk rejected samples from squeezing but may relax low-risk rejected samples too much and weaken preference discrimination. The best overall balance is obtained at $\lambda=0.6$, supporting the need for moderate rather than uniform relaxation.

\section{Case Study}

\begin{figure}
    \centering
    \includegraphics[width=0.96\linewidth]{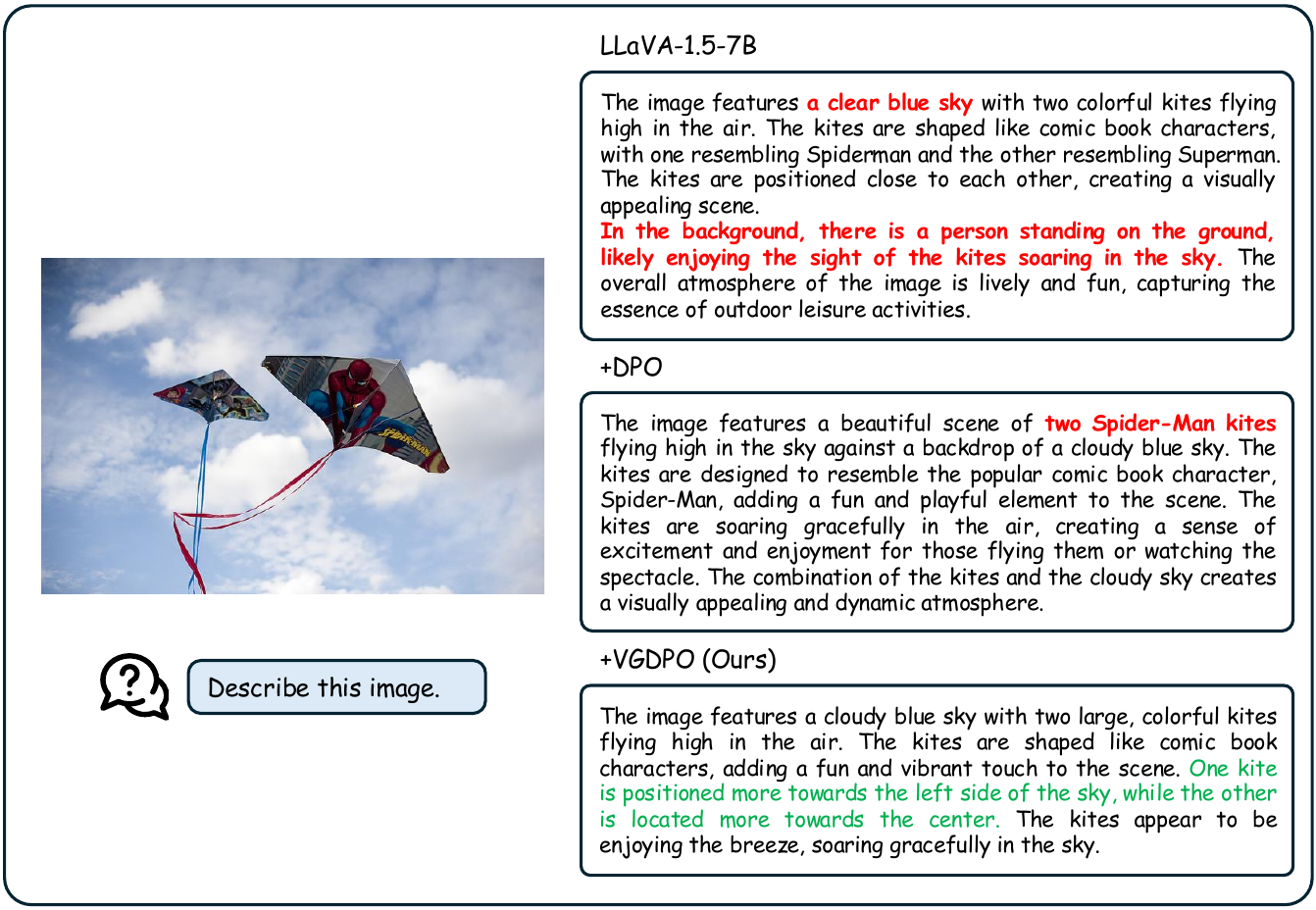}
    \caption{Case study on LLaVA-1.5-7B, comparing responses from the base model, DPO, and VGDPO. Hallucinated content is highlighted in \textcolor{red}{\textbf{red}}, and more accurate or richer VGDPO output is highlighted in \textcolor{deepgreen}{\textbf{green}}.}
    \label{fig:case_1}
\end{figure}

\begin{figure}
    \centering
    \includegraphics[width=0.96\linewidth]{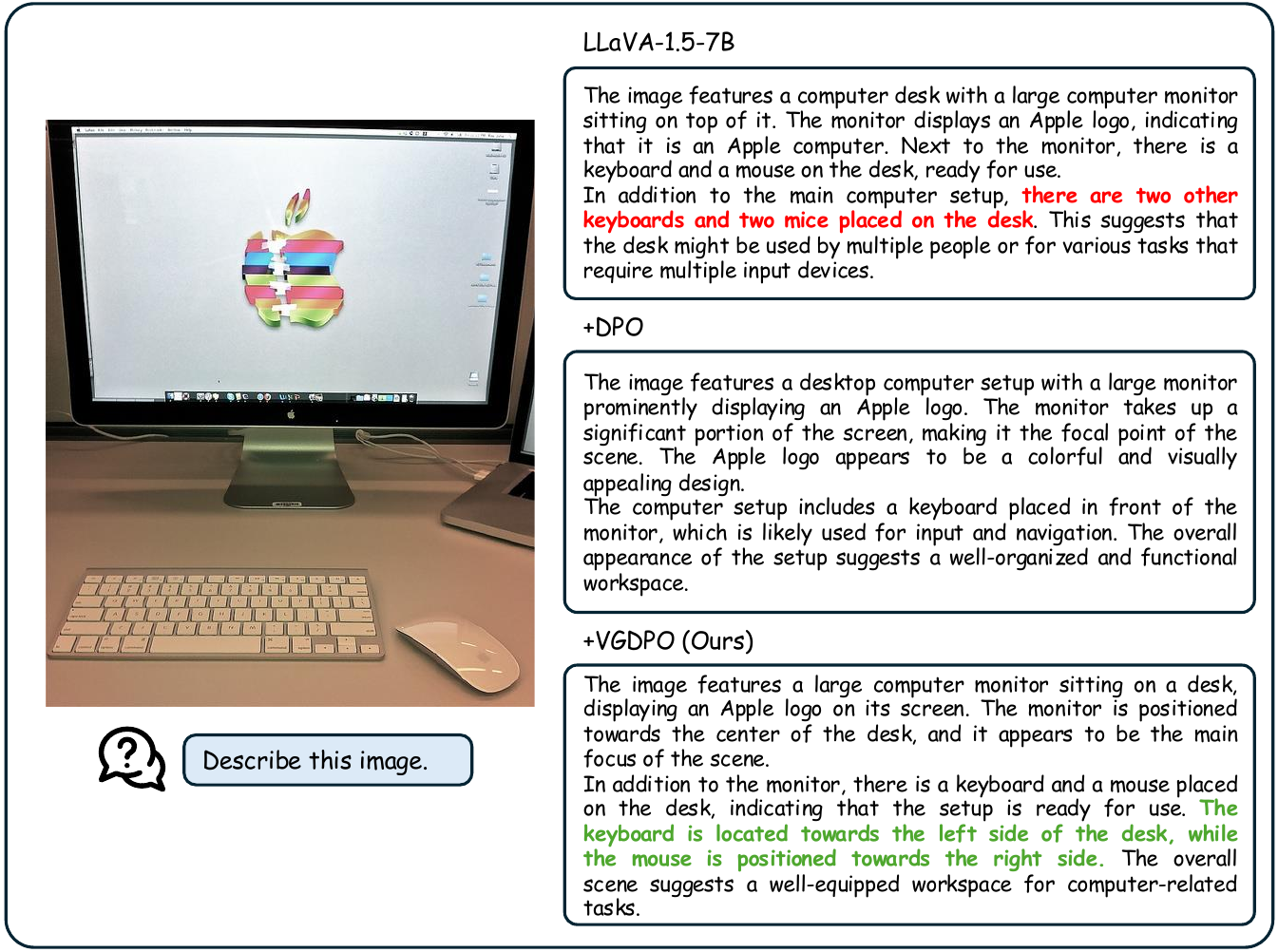}
    \caption{Case study on LLaVA-1.5-7B, comparing responses from the base model, DPO, and VGDPO. Hallucinated content is highlighted in \textcolor{red}{\textbf{red}}, and more accurate or richer VGDPO output is highlighted in \textcolor{deepgreen}{\textbf{green}}.}
    \label{fig:case_2}
\end{figure}

\begin{figure}
    \centering
    \includegraphics[width=\linewidth]{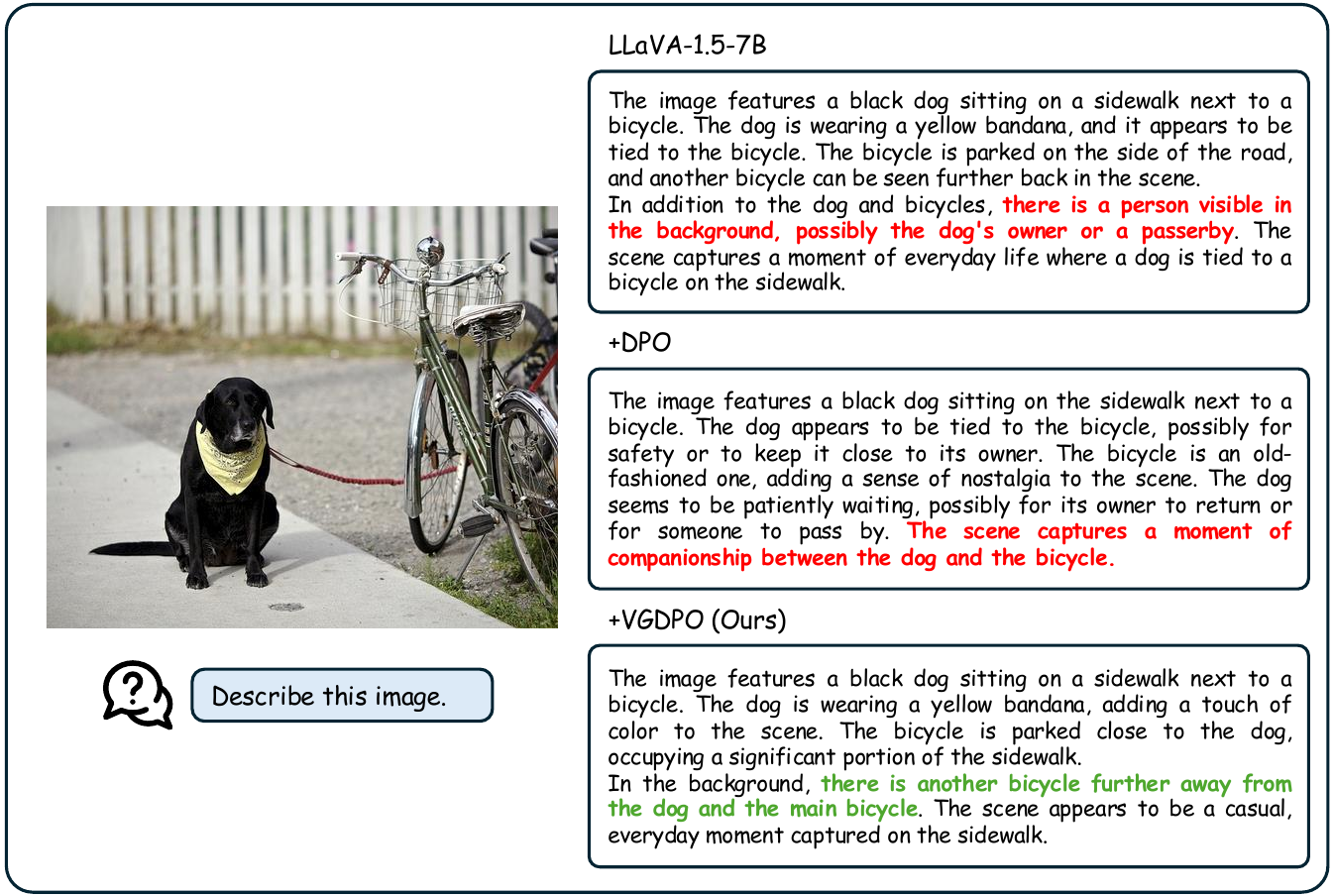}
    \caption{Case study on LLaVA-1.5-7B, comparing responses from the base model, DPO, and VGDPO. Hallucinated content is highlighted in \textcolor{red}{\textbf{red}}, and more accurate or richer VGDPO output is highlighted in \textcolor{deepgreen}{\textbf{green}}.}
    \label{fig:case_3}
\end{figure}

\begin{figure}
    \centering
    \includegraphics[width=\linewidth]{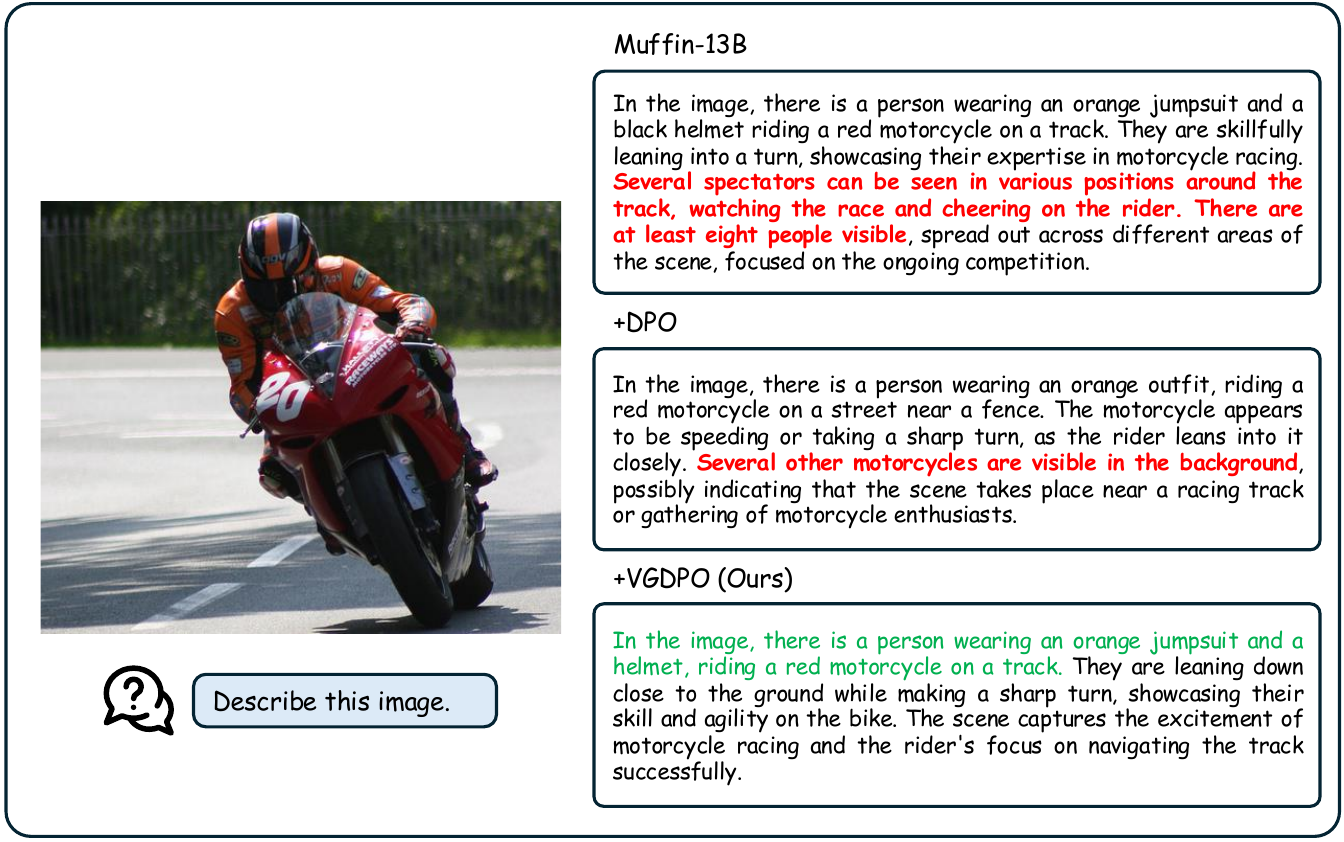}
    \caption{Case study on Muffin-13B, comparing responses from the base model, DPO, and VGDPO. Hallucinated content is highlighted in \textcolor{red}{\textbf{red}}, and more accurate or richer VGDPO output is highlighted in \textcolor{deepgreen}{\textbf{green}}.}
    \label{fig:case_4}
\end{figure}

\begin{figure}
    \centering
    \includegraphics[width=\linewidth]{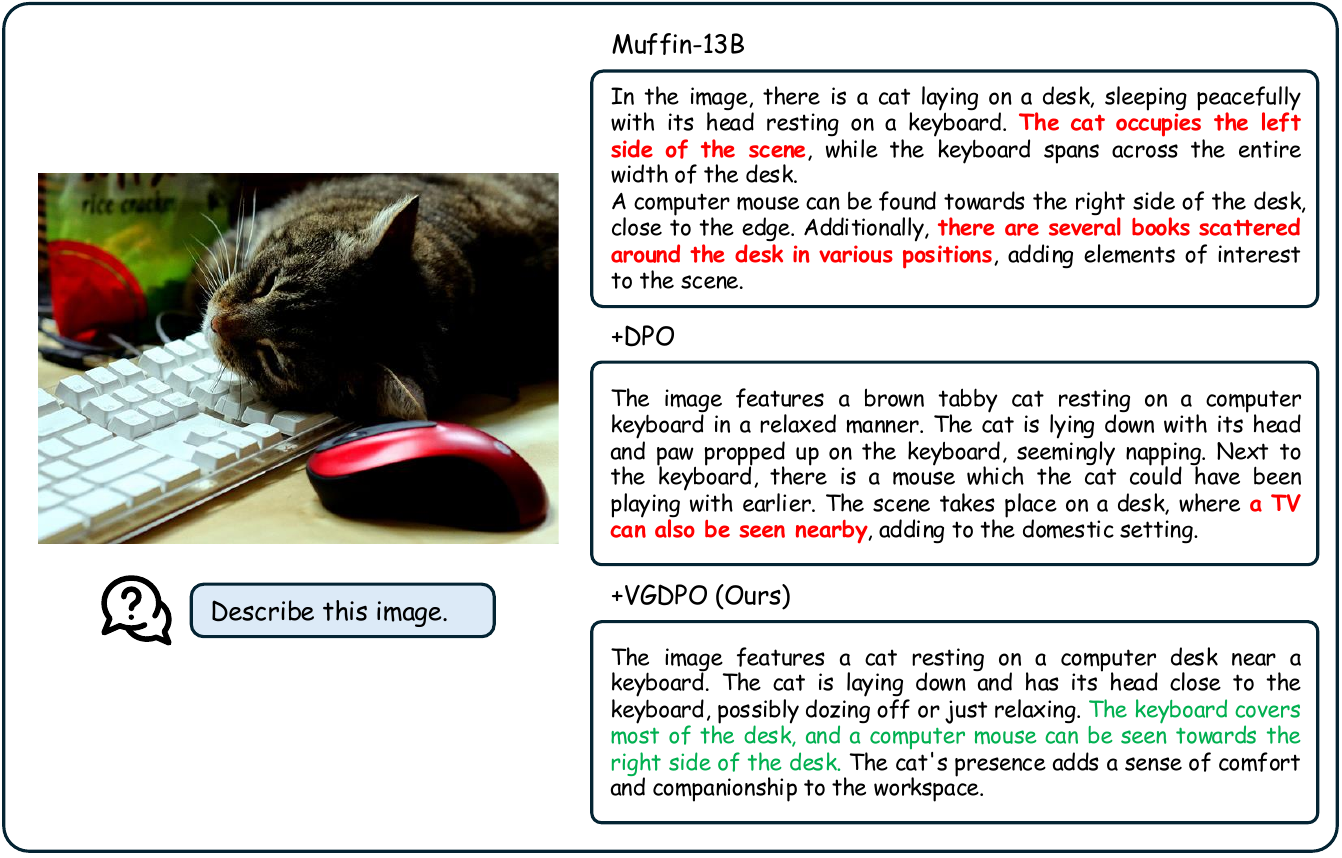}
    \caption{Case study on Muffin-13B, comparing responses from the base model, DPO, and VGDPO. Hallucinated content is highlighted in \textcolor{red}{\textbf{red}}, and more accurate or richer VGDPO output is highlighted in \textcolor{deepgreen}{\textbf{green}}.}
    \label{fig:case_5}
\end{figure}

\begin{figure}
    \centering
    \includegraphics[width=\linewidth]{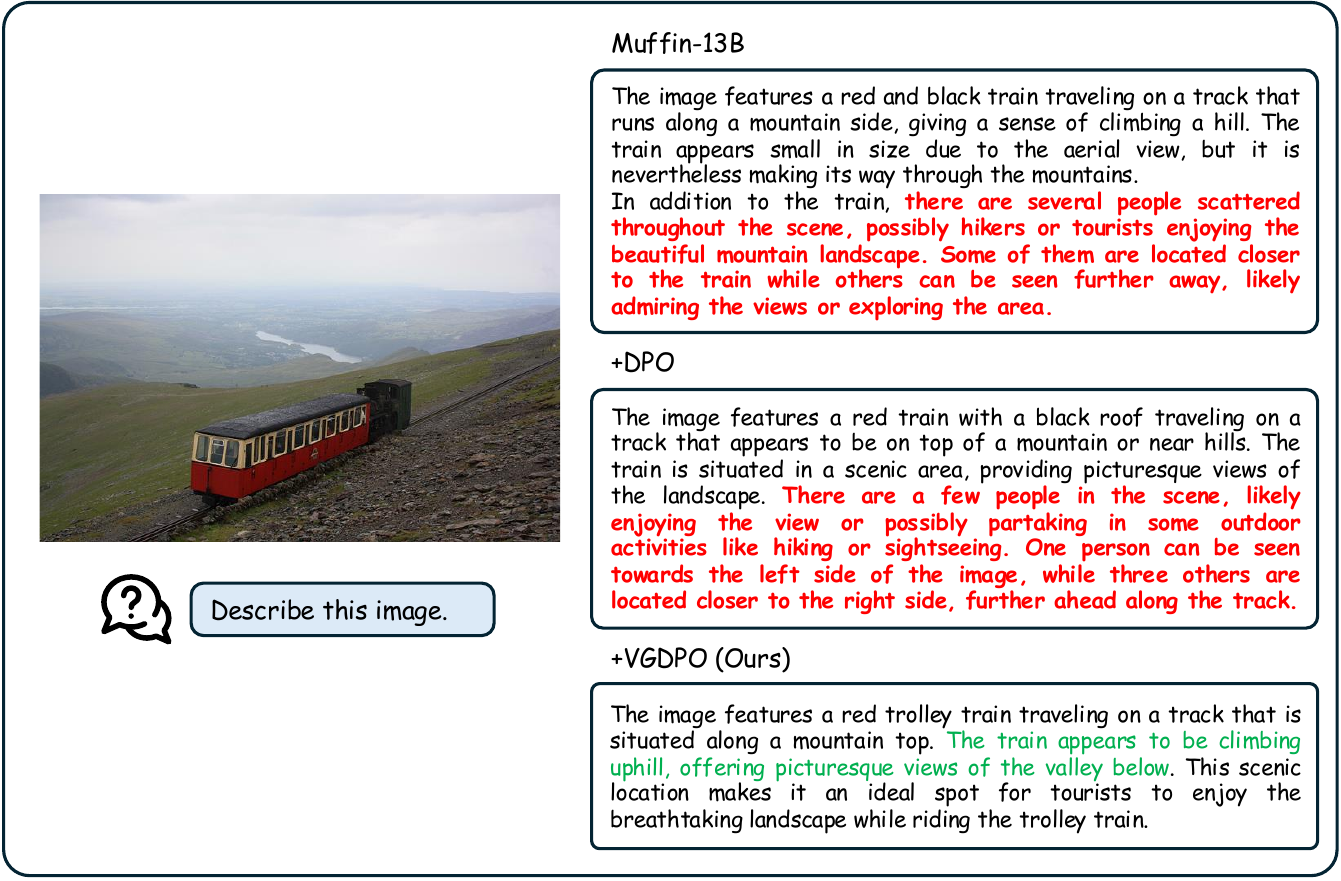}
    \caption{Case study on Muffin-13B, comparing responses from the base model, DPO, and VGDPO. Hallucinated content is highlighted in \textcolor{red}{\textbf{red}}, and more accurate or richer VGDPO output is highlighted in \textcolor{deepgreen}{\textbf{green}}.}
    \label{fig:case_6}
\end{figure}

Figures~\ref{fig:case_1}--\ref{fig:case_6} show qualitative examples of model responses, where hallucinated content is marked in red and more accurate or richer VGDPO outputs are marked in green. Compared with the base models and DPO, VGDPO produces fewer hallucinated descriptions, showing that relaxing high-risk rejected updates and strengthening visual supervision can improve grounding. These cases further demonstrate the effectiveness of VGDPO in improving visual grounding without sacrificing response informativeness.

\section{Broader Impacts}
\label{appendix:broader_impacts}

This work may improve visual grounding and reduce hallucination in MLLMs, which can benefit downstream visual question answering, educational assistance, accessibility tools, human--AI interaction, and other image-based assistance scenarios. However, stronger multimodal generation can also be misused, intentionally or unintentionally, to produce more convincing but incorrect content, and models trained with VGDPO may still make mistakes on ambiguous images, fine-grained visual details, or knowledge-intensive queries. Therefore, hallucination mitigation should not be treated as a guarantee of factual correctness or as a substitute for human verification in high-stakes settings. Practical deployment should combine methods such as VGDPO with careful evaluation, user-facing uncertainty communication, and safeguards against misleading visual content.

%% file: neurips_2026.bib
@inproceedings{ren2025learning,
  title={Learning Dynamics of {LLM} Finetuning},
  author={Yi Ren and Danica J. Sutherland},
  booktitle={The Thirteenth International Conference on Learning Representations},
  year={2025},
  url={https://openreview.net/forum?id=tPNHOoZFl9}
}

@inproceedings{wang2025vpo,
  title={{VPO}: Reasoning Preferences Optimization Based on {$\mathcal{V}$}-Usable Information},
  author={Zecheng Wang and Chunshan Li and Yupeng Zhang and Han Liu and Bingning Wang and Dianhui Chu and Dianbo Sui},
  booktitle={The Thirty-ninth Annual Conference on Neural Information Processing Systems},
  year={2025},
  url={https://openreview.net/forum?id=LCZmI3iM8X}
}

@inproceedings{ethayarajh2022understanding,
  title={Understanding dataset difficulty with $\mathcal{V}$-usable information},
  author={Ethayarajh, Kawin and Choi, Yejin and Swayamdipta, Swabha},
  booktitle={International Conference on Machine Learning},
  pages={5988--6008},
  year={2022},
  organization={PMLR}
}

@inproceedings{Xu2020A,
  title={A Theory of Usable Information under Computational Constraints},
  author={Yilun Xu and Shengjia Zhao and Jiaming Song and Russell Stewart and Stefano Ermon},
  booktitle={International Conference on Learning Representations},
  year={2020},
  url={https://openreview.net/forum?id=r1eBeyHFDH}
}

@article{zhang2025learning,
  title={Learning dynamics of vlm finetuning},
  author={Zhang, Jusheng and Cai, Kaitong and Yang, Jing and Wang, Keze},
  journal={arXiv preprint arXiv:2510.11978},
  year={2025}
}

@article{bai2025qwen25vl,
  title={Qwen2.5-VL Technical Report},
  author={Bai, Shuai and Chen, Keqin and Liu, Xuejing and Wang, Jialin and Ge, Wenbin and Song, Sibo and Dang, Kai and Wang, Peng and Wang, Shijie and Tang, Jun and others},
  journal={arXiv preprint arXiv:2502.13923},
  year={2025}
}

@article{bai2025qwen3,
  title={Qwen3-vl technical report},
  author={Bai, Shuai and Cai, Yuxuan and Chen, Ruizhe and Chen, Keqin and Chen, Xionghui and Cheng, Zesen and Deng, Lianghao and Ding, Wei and Gao, Chang and Ge, Chunjiang and others},
  journal={arXiv preprint arXiv:2511.21631},
  year={2025}
}

@inproceedings{leng2024mitigating,
  title={Mitigating object hallucinations in large vision-language models through visual contrastive decoding},
  author={Leng, Sicong and Zhang, Hang and Chen, Guanzheng and Li, Xin and Lu, Shijian and Miao, Chunyan and Bing, Lidong},
  booktitle={Proceedings of the IEEE/CVF Conference on Computer Vision and Pattern Recognition},
  pages={13872--13882},
  year={2024}
}

@inproceedings{liu2026videotempo,
  title={VideoTemp-o3: Harmonizing Temporal Grounding and Video Understanding in Agentic Thinking-with-Videos},
  author={Wenqi Liu and Yunxiao Wang and Shijie Ma and Meng Liu and Qile Su and Tianke Zhang and Haonan fan and Changyi Liu and Kaiyu Jiang and Jiankang Chen and Kaiyu Tang and Bin Wen and Fan Yang and Tingting Gao and Han Li and Yinwei Wei and Xuemeng Song},
  booktitle={Forty-third International Conference on Machine Learning},
  year={2026},
  url={https://openreview.net/forum?id=DlKdI669OM}
}

@article{liu2026thinking,
  title={Thinking Beyond Videos: Unifying Video Reasoning and Deep Research for Open-World Video Agents},
  author={Liu, Wenqi and Ma, Shijie and Wang, Yunxiao and Liu, Meng and Su, Qile and Liu, Han and Hou, Bohan and Wang, Zeyu and Zheng, Xuanyu and Liu, Changyi and others},
  journal={arXiv preprint arXiv:2608.23329},
  year={2026}
}

@inproceedings{wang2026time,
  title={Time: Temporal-sensitive multi-dimensional instruction tuning and robust benchmarking for video-llms},
  author={Wang, Yunxiao and Liu, Meng and Liu, Wenqi and Song, Xuemeng and Wen, Bin and Yang, Fan and Gao, Tingting and Zhang, Di and Zhou, Guorui and Nie, Liqiang},
  booktitle={Proceedings of the AAAI Conference on Artificial Intelligence},
  volume={40},
  number={12},
  pages={10323--10331},
  year={2026}
}

@inproceedings{ma2025genhancer,
  title={Genhancer: Imperfect generative models are secretly strong vision-centric enhancers},
  author={Ma, Shijie and Ge, Yuying and Wang, Teng and Guo, Yuxin and Ge, Yixiao and Shan, Ying},
  booktitle={2025 IEEE/CVF International Conference on Computer Vision (ICCV)},
  pages={24402--24412},
  year={2025},
  organization={IEEE}
}

@article{ma2026happy++,
  title={Happy++: Towards Stable and Unified Continual Generalized Category Discovery},
  author={Ma, Shijie and Zhu, Fei and Guo, Yuxin and Wang, Meng and Liu, Wenzhuo and Zhong, Zhun and Zhang, Xu-Yao and Liu, Cheng-Lin},
  year={2026},
  publisher={TechRxiv}
}

@inproceedings{wang2024mitigating,
  title={Mitigating hallucinations in large vision-language models with instruction contrastive decoding},
  author={Wang, Xintong and Pan, Jingheng and Ding, Liang and Biemann, Chris},
  booktitle={Findings of the Association for Computational Linguistics: ACL 2024},
  pages={15840--15853},
  year={2024}
}

@article{rafailov2023direct,
  title={Direct preference optimization: Your language model is secretly a reward model},
  author={Rafailov, Rafael and Sharma, Archit and Mitchell, Eric and Manning, Christopher D and Ermon, Stefano and Finn, Chelsea},
  journal={Advances in neural information processing systems},
  volume={36},
  pages={53728--53741},
  year={2023}
}

@article{bradley1952rank,
  title={Rank analysis of incomplete block designs: I. the method of paired comparisons},
  author={Bradley, Ralph Allan and Terry, Milton E},
  journal={Biometrika},
  volume={39},
  number={3/4},
  pages={324--345},
  year={1952},
  publisher={JSTOR}
}

@inproceedings{wang2024mdpo,
  title={mdpo: Conditional preference optimization for multimodal large language models},
  author={Wang, Fei and Zhou, Wenxuan and Huang, James Y and Xu, Nan and Zhang, Sheng and Poon, Hoifung and Chen, Muhao},
  booktitle={Proceedings of the 2024 Conference on Empirical Methods in Natural Language Processing},
  pages={8078--8088},
  year={2024}
}

@inproceedings{xie2024v,
  title={V-dpo: Mitigating hallucination in large vision language models via vision-guided direct preference optimization},
  author={Xie, Yuxi and Li, Guanzhen and Xu, Xiao and Kan, Min-Yen},
  booktitle={Findings of the Association for Computational Linguistics: EMNLP 2024},
  pages={13258--13273},
  year={2024}
}

@inproceedings{jiang2025modality,
  title={Modality-fair preference optimization for trustworthy MLLM alignment},
  author={Jiang, Songtao and Zhang, Yan and Chen, Ruizhe and Hu, Tianxiang and Jin, Yeying and He, Qinglin and Feng, Yang and Wu, Jian and Liu, Zuozhu},
  booktitle={Proceedings of the Thirty-Fourth International Joint Conference on Artificial Intelligence},
  pages={403--411},
  year={2025}
}

@inproceedings{yang2025mitigating,
  title={Mitigating hallucinations in large vision-language models via dpo: On-policy data hold the key},
  author={Yang, Zhihe and Luo, Xufang and Han, Dongqi and Xu, Yunjian and Li, Dongsheng},
  booktitle={Proceedings of the IEEE/CVF Conference on Computer Vision and Pattern Recognition},
  pages={10610--10620},
  year={2025}
}

@inproceedings{liu2025mitigating,
  title={Mitigating Hallucination Through Theory-Consistent Symmetric Multimodal Preference Optimization},
  author={Wenqi Liu and Xuemeng Song and Jiaxi Li and Yinwei Wei and Na Zheng and Jianhua Yin and Liqiang Nie},
  booktitle={The Thirty-ninth Annual Conference on Neural Information Processing Systems},
  year={2025},
  url={https://openreview.net/forum?id=tIW29IpCwG}
}

@article{li2025mitigating,
  title={Mitigating Visual Hallucinations via Semantic Curriculum Preference Optimization in MLLMs},
  author={Li, Yuanshuai and Yan, Yuping and Tang, Junfeng and Li, Yunxuan and Zheng, Zeqi and Jin, Yaochu},
  journal={arXiv preprint arXiv:2509.24491},
  year={2025}
}

@article{li2026iris,
  title={IRIS: Implicit Reward-Guided Internal Sifting for Mitigating Multimodal Hallucination},
  author={Li, Yuanshuai and Yan, Yuping and Han, Jirui and Ming, Fei and Lv, Lingjuan and Jin, Yaochu},
  journal={arXiv preprint arXiv:2602.01769},
  year={2026}
}

@article{zhao2023beyond,
  title={Beyond hallucinations: Enhancing lvlms through hallucination-aware direct preference optimization},
  author={Zhao, Zhiyuan and Wang, Bin and Ouyang, Linke and Dong, Xiaoyi and Wang, Jiaqi and He, Conghui},
  journal={arXiv preprint arXiv:2311.16839},
  year={2023}
}

@inproceedings{xiao2025detecting,
  title={Detecting and mitigating hallucination in large vision language models via fine-grained ai feedback},
  author={Xiao, Wenyi and Huang, Ziwei and Gan, Leilei and He, Wanggui and Li, Haoyuan and Yu, Zhelun and Shu, Fangxun and Jiang, Hao and Zhu, Linchao},
  booktitle={Proceedings of the AAAI Conference on Artificial Intelligence},
  volume={39},
  number={24},
  pages={25543--25551},
  year={2025}
}

@inproceedings{sun2024aligning,
  title={Aligning large multimodal models with factually augmented rlhf},
  author={Sun, Zhiqing and Shen, Sheng and Cao, Shengcao and Liu, Haotian and Li, Chunyuan and Shen, Yikang and Gan, Chuang and Gui, Liangyan and Wang, Yu-Xiong and Yang, Yiming and others},
  booktitle={Findings of the Association for Computational Linguistics: ACL 2024},
  pages={13088--13110},
  year={2024}
}

@article{zhou2024aligning,
  title={Aligning modalities in vision large language models via preference fine-tuning},
  author={Zhou, Yiyang and Cui, Chenhang and Rafailov, Rafael and Finn, Chelsea and Yao, Huaxiu},
  journal={arXiv preprint arXiv:2402.11411},
  year={2024}
}

@inproceedings{sarkar2025mitigating,
  title={Mitigating Object Hallucination in {MLLM}s via Data-augmented Phrase-level Alignment},
  author={Pritam Sarkar and Sayna Ebrahimi and Ali Etemad and Ahmad Beirami and Sercan O Arik and Tomas Pfister},
  booktitle={The Thirteenth International Conference on Learning Representations},
  year={2025},
  url={https://openreview.net/forum?id=yG1fW8igzP}
}

@inproceedings{yu2025rlaif,
  title={Rlaif-v: Open-source ai feedback leads to super gpt-4v trustworthiness},
  author={Yu, Tianyu and Zhang, Haoye and Li, Qiming and Xu, Qixin and Yao, Yuan and Chen, Da and Lu, Xiaoman and Cui, Ganqu and Dang, Yunkai and He, Taiwen and others},
  booktitle={Proceedings of the Computer Vision and Pattern Recognition Conference},
  pages={19985--19995},
  year={2025}
}

@inproceedings{he2025systematic,
  title={Systematic Reward Gap Optimization for Mitigating {VLM} Hallucinations},
  author={Lehan He and Zeren Chen and Zhelun Shi and Tianyu Yu and Lu Sheng and Jing Shao},
  booktitle={The Thirty-ninth Annual Conference on Neural Information Processing Systems},
  year={2025},
  url={https://openreview.net/forum?id=fJRuMulPkc}
}

@inproceedings{yu2024rlhf,
  title={Rlhf-v: Towards trustworthy mllms via behavior alignment from fine-grained correctional human feedback},
  author={Yu, Tianyu and Yao, Yuan and Zhang, Haoye and He, Taiwen and Han, Yifeng and Cui, Ganqu and Hu, Jinyi and Liu, Zhiyuan and Zheng, Hai-Tao and Sun, Maosong and others},
  booktitle={Proceedings of the IEEE/CVF Conference on Computer Vision and Pattern Recognition},
  pages={13807--13816},
  year={2024}
}

@article{yu2023reformulating,
  title={Reformulating vision-language foundation models and datasets towards universal multimodal assistants},
  author={Yu, Tianyu and Hu, Jinyi and Yao, Yuan and Zhang, Haoye and Zhao, Yue and Wang, Chongyi and Wang, Shan and Pan, Yinxv and Xue, Jiao and Li, Dahai and others},
  journal={arXiv preprint arXiv:2310.00653},
  year={2023}
}

@inproceedings{liu2023visual,
  title={Visual Instruction Tuning},
  author={Haotian Liu and Chunyuan Li and Qingyang Wu and Yong Jae Lee},
  booktitle={Thirty-seventh Conference on Neural Information Processing Systems},
  year={2023},
  url={https://openreview.net/forum?id=w0H2xGHlkw}
}

@inproceedings{fu2025chip,
  title={CHiP: Cross-modal Hierarchical Direct Preference Optimization for Multimodal {LLM}s},
  author={Jinlan Fu and huangfushenzhen and Hao Fei and Xiaoyu Shen and Bryan Hooi and Xipeng Qiu and See-Kiong Ng},
  booktitle={The Thirteenth International Conference on Learning Representations},
  year={2025},
  url={https://openreview.net/forum?id=7lpDn2MhM2}
}

@article{schulman2017proximal,
  title={Proximal policy optimization algorithms},
  author={Schulman, John and Wolski, Filip and Dhariwal, Prafulla and Radford, Alec and Klimov, Oleg},
  journal={arXiv preprint arXiv:1707.06347},
  year={2017}
}

@article{shao2024deepseekmath,
  title={Deepseekmath: Pushing the limits of mathematical reasoning in open language models},
  author={Shao, Zhihong and Wang, Peiyi and Zhu, Qihao and Xu, Runxin and Song, Junxiao and Bi, Xiao and Zhang, Haowei and Zhang, Mingchuan and Li, YK and Wu, Yang and others},
  journal={arXiv preprint arXiv:2402.03300},
  year={2024}
}

@inproceedings{agarwal2024policy,
  title={On-policy distillation of language models: Learning from self-generated mistakes},
  author={Agarwal, Rishabh and Vieillard, Nino and Zhou, Yongchao and Stanczyk, Piotr and Garea, Sabela Ramos and Geist, Matthieu and Bachem, Olivier},
  booktitle={The twelfth international conference on learning representations},
  year={2024}
}

@article{lu2025onpolicydistillation,
  author = {Kevin Lu and Thinking Machines Lab},
  title = {On-Policy Distillation},
  journal = {Thinking Machines Lab: Connectionism},
  year = {2025},
  note = {https://thinkingmachines.ai/blog/on-policy-distillation},
  doi = {10.64434/tml.20251026},
}

@article{xiong2023iterative,
  title={Iterative preference learning from human feedback: Bridging theory and practice for rlhf under kl-constraint},
  author={Xiong, Wei and Dong, Hanze and Ye, Chenlu and Wang, Ziqi and Zhong, Han and Ji, Heng and Jiang, Nan and Zhang, Tong},
  journal={arXiv preprint arXiv:2312.11456},
  year={2023}
}

@article{guo2024direct,
  title={Direct language model alignment from online ai feedback},
  author={Guo, Shangmin and Zhang, Biao and Liu, Tianlin and Liu, Tianqi and Khalman, Misha and Llinares, Felipe and Rame, Alexandre and Mesnard, Thomas and Zhao, Yao and Piot, Bilal and others},
  journal={arXiv preprint arXiv:2402.04792},
  year={2024}
}

@article{qi2024online,
  title={Online dpo: Online direct preference optimization with fast-slow chasing},
  author={Qi, Biqing and Li, Pengfei and Li, Fangyuan and Gao, Junqi and Zhang, Kaiyan and Zhou, Bowen},
  journal={arXiv preprint arXiv:2406.05534},
  year={2024}
}

@inproceedings{yu2026optimizing,
  title={Optimizing LVLMs with On-Policy Data for Effective Hallucination Mitigation},
  author={Yu, Chengzhi and Xu, Yifan and Chen, Yifan and Zhang, Wenyi},
  booktitle={Proceedings of the IEEE/CVF Winter Conference on Applications of Computer Vision},
  pages={4733--4743},
  year={2026}
}

@article{wang2020minilm,
  title={Minilm: Deep self-attention distillation for task-agnostic compression of pre-trained transformers},
  author={Wang, Wenhui and Wei, Furu and Dong, Li and Bao, Hangbo and Yang, Nan and Zhou, Ming},
  journal={Advances in neural information processing systems},
  volume={33},
  pages={5776--5788},
  year={2020}
}

@inproceedings{radford2021learning,
  title={Learning transferable visual models from natural language supervision},
  author={Radford, Alec and Kim, Jong Wook and Hallacy, Chris and Ramesh, Aditya and Goh, Gabriel and Agarwal, Sandhini and Sastry, Girish and Askell, Amanda and Mishkin, Pamela and Clark, Jack and others},
  booktitle={International conference on machine learning},
  pages={8748--8763},
  year={2021},
  organization={PmLR}
}

@article{zheng2023judging,
  title={Judging llm-as-a-judge with mt-bench and chatbot arena},
  author={Zheng, Lianmin and Chiang, Wei-Lin and Sheng, Ying and Zhuang, Siyuan and Wu, Zhanghao and Zhuang, Yonghao and Lin, Zi and Li, Zhuohan and Li, Dacheng and Xing, Eric and others},
  journal={Advances in neural information processing systems},
  volume={36},
  pages={46595--46623},
  year={2023}
}

@misc{vicuna2023,
    title = {Vicuna: An Open-Source Chatbot Impressing GPT-4 with 90\%* ChatGPT Quality},
    url = {https://lmsys.org/blog/2023-03-30-vicuna/},
    author = {Chiang, Wei-Lin and Li, Zhuohan and Lin, Zi and Sheng, Ying and Wu, Zhanghao and Zhang, Hao and Zheng, Lianmin and Zhuang, Siyuan and Zhuang, Yonghao and Gonzalez, Joseph E. and Stoica, Ion and Xing, Eric P.},
    month = {March},
    year = {2023}
}

@article{bao2021beit,
  title={Beit: Bert pre-training of image transformers},
  author={Bao, Hangbo and Dong, Li and Piao, Songhao and Wei, Furu},
  journal={arXiv preprint arXiv:2106.08254},
  year={2021}
}

@inproceedings{wang2023image,
  title={Image as a foreign language: Beit pretraining for vision and vision-language tasks},
  author={Wang, Wenhui and Bao, Hangbo and Dong, Li and Bjorck, Johan and Peng, Zhiliang and Liu, Qiang and Aggarwal, Kriti and Mohammed, Owais Khan and Singhal, Saksham and Som, Subhojit and others},
  booktitle={Proceedings of the IEEE/CVF Conference on Computer Vision and Pattern Recognition},
  pages={19175--19186},
  year={2023}
}

@article{achiam2023gpt,
  title={Gpt-4 technical report},
  author={Achiam, Josh and Adler, Steven and Agarwal, Sandhini and Ahmad, Lama and Akkaya, Ilge and Aleman, Florencia Leoni and Almeida, Diogo and Altenschmidt, Janko and Altman, Sam and Anadkat, Shyamal and others},
  journal={arXiv preprint arXiv:2303.08774},
  year={2023}
}

@article{wang2023amber,
  title={Amber: An llm-free multi-dimensional benchmark for mllms hallucination evaluation},
  author={Wang, Junyang and Wang, Yuhang and Xu, Guohai and Zhang, Jing and Gu, Yukai and Jia, Haitao and Wang, Jiaqi and Xu, Haiyang and Yan, Ming and Zhang, Ji and others},
  journal={arXiv preprint arXiv:2311.07397},
  year={2023}
}

@inproceedings{guan2024hallusionbench,
  title={Hallusionbench: an advanced diagnostic suite for entangled language hallucination and visual illusion in large vision-language models},
  author={Guan, Tianrui and Liu, Fuxiao and Wu, Xiyang and Xian, Ruiqi and Li, Zongxia and Liu, Xiaoyu and Wang, Xijun and Chen, Lichang and Huang, Furong and Yacoob, Yaser and others},
  booktitle={Proceedings of the IEEE/CVF conference on computer vision and pattern recognition},
  pages={14375--14385},
  year={2024}
}

@inproceedings{li2023evaluating,
  title={Evaluating object hallucination in large vision-language models},
  author={Li, Yifan and Du, Yifan and Zhou, Kun and Wang, Jinpeng and Zhao, Wayne Xin and Wen, Ji-Rong},
  booktitle={Proceedings of the 2023 conference on empirical methods in natural language processing},
  pages={292--305},
  year={2023}
}

@inproceedings{hendrycks2018benchmarking,
  title={Benchmarking Neural Network Robustness to Common Corruptions and Perturbations},
  author={Dan Hendrycks and Thomas Dietterich},
  booktitle={International Conference on Learning Representations},
  year={2019},
  url={https://openreview.net/forum?id=HJz6tiCqYm},
}

@inproceedings{liu2024mmbench,
  title={Mmbench: Is your multi-modal model an all-around player?},
  author={Liu, Yuan and Duan, Haodong and Zhang, Yuanhan and Li, Bo and Zhang, Songyang and Zhao, Wangbo and Yuan, Yike and Wang, Jiaqi and He, Conghui and Liu, Ziwei and others},
  booktitle={European conference on computer vision},
  pages={216--233},
  year={2024},
  organization={Springer}
}

@inproceedings{yu2024mmvet,
  title={{MM}-Vet: Evaluating Large Multimodal Models for Integrated Capabilities},
  author={Weihao Yu and Zhengyuan Yang and Linjie Li and Jianfeng Wang and Kevin Lin and Zicheng Liu and Xinchao Wang and Lijuan Wang},
  booktitle={Forty-first International Conference on Machine Learning},
  year={2024},
  url={https://openreview.net/forum?id=KOTutrSR2y}
}

@inproceedings{fu2026mme,
  title={{MME}: A Comprehensive Evaluation Benchmark for Multimodal Large Language Models},
  author={Chaoyou Fu and Peixian Chen and Yunhang Shen and Yulei Qin and Mengdan Zhang and Xu Lin and Jinrui Yang and Xiawu Zheng and Ke Li and Xing Sun and Yunsheng Wu and Rongrong Ji and Caifeng Shan and Ran He},
  booktitle={The Thirty-ninth Annual Conference on Neural Information Processing Systems Datasets and Benchmarks Track},
  year={2026},
  url={https://openreview.net/forum?id=DgH9YCsqWm}
}
